%% file: main.tex
\documentclass[10pt,twocolumn,letterpaper]{article}
\usepackage[pagenumbers]{cvpr}
\usepackage[T1]{fontenc}
\usepackage{amsmath,amssymb,amsthm,bm}
\usepackage{graphicx,booktabs,array,multirow,xcolor}
\usepackage{colortbl}
\usepackage{microtype}
\usepackage{tikz}
\usetikzlibrary{arrows.meta}
\usepackage{enumitem}
\usepackage{algorithm,algpseudocode}
\usepackage{float}
\usepackage{placeins}
\usepackage{balance}
\usepackage{xurl}
\usepackage[colorlinks=true,allcolors=blue!45!black,bookmarksnumbered=true]{hyperref}
\setlist[itemize]{leftmargin=1.1em,itemsep=.5pt,topsep=2pt}

\graphicspath{{figures/}}

\newcommand{\propY}{\ensuremath{\checkmark}}
\newcommand{\propN}{\ensuremath{\times}}
\definecolor{benchBlue}{HTML}{E7EEF5}
\definecolor{benchGold}{HTML}{F3EDE1}
\definecolor{oursTint}{gray}{0.92}
\definecolor{rankBest}{HTML}{FFB3A6}
\definecolor{rankNext}{HTML}{FFD4B3}
\definecolor{rankLast}{HTML}{FFFFB3}
\newcommand{\rankFirst}[1]{\cellcolor{rankBest}#1}
\newcommand{\rankSecond}[1]{\cellcolor{rankNext}#1}
\newcommand{\rankThird}[1]{\cellcolor{rankLast}#1}
\newcommand{\rankLegend}{\colorbox{rankBest}{\rule{0pt}{.8ex}\hspace{.65em}}, \colorbox{rankNext}{\rule{0pt}{.8ex}\hspace{.65em}}, and \colorbox{rankLast}{\rule{0pt}{.8ex}\hspace{.65em}}}

\input{numbers.tex}
\title{VoxelAtlas: Reconstructing Real-World Scenes as Parametric Surfaces}
\author{Xuan Lin\textsuperscript{1}, Qingshan Xu\textsuperscript{2}, Yuanyuan Liu\textsuperscript{1}, Yuhua Qian\textsuperscript{3}, Kun Sun\textsuperscript{1}\\[2pt]
{\small \textsuperscript{1}\kern0.12em China University of Geosciences (Wuhan)\quad \textsuperscript{2}\kern0.12em University of Science and Technology of China}\\
{\small \textsuperscript{3}\kern0.12em Shanxi University}}
\date{}
\hypersetup{pdftitle={VoxelAtlas: Reconstructing Real-World Scenes as Parametric Surfaces},pdfauthor={Xuan Lin, Qingshan Xu, Yuanyuan Liu, Yuhua Qian, Kun Sun},pdfsubject={Real-world scene reconstruction as explicitly connected parametric surface networks}}
\begin{document}\raggedbottom
\pagestyle{plain}
\twocolumn[{%
\begingroup
\renewcommand\twocolumn[1][]{#1}%
\maketitle
\centering
\includegraphics[width=\textwidth]{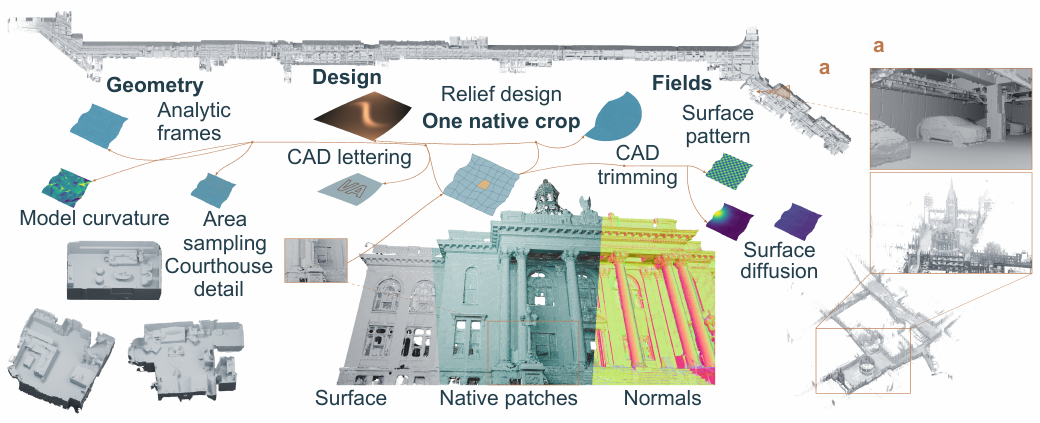}\par
\captionof{figure}{\textbf{Scene reconstruction and native surface operations with VoxelAtlas.} VoxelAtlas constructs parametric surface networks with explicit connectivity and exact shared boundaries directly from point observations, with examples spanning indoor spaces, complex buildings, and large environments. Courthouse shows the reconstructed geometry, native patches, and normals; the same extracted local region supports geometric queries, shape design, CAD operations, and cross-patch field computation. These operations directly use native local parameters, shared boundaries, and analytic geometry.}\label{fig:overview}
\vspace{3pt}
\endgroup
}]
\begin{figure*}[t]
\centering
\includegraphics[width=\textwidth]{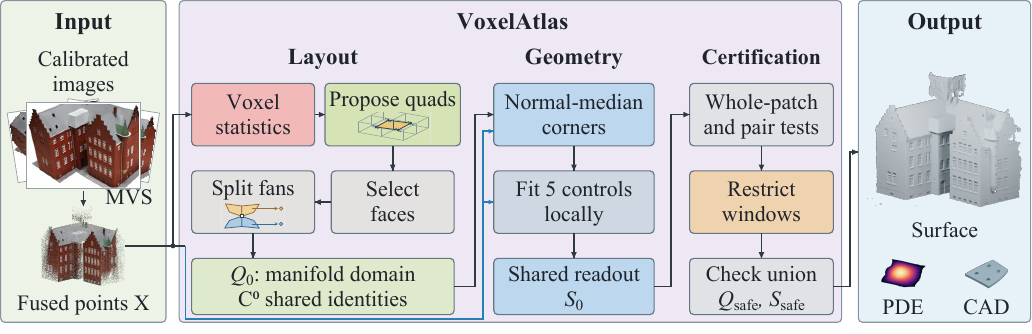}
\caption{\textbf{VoxelAtlas construction and surface operations.} The images, fused MVS observations $X$, and reconstruction show DTU scan24. Layout establishes an oriented manifold domain $Q_0$ and shared-boundary identities that enable exact $C^0$ continuity. Subsequent geometry construction realizes this continuity by sharing boundary control coefficients, obtained from $X$ through normal-median corner placement, local five-control fitting, and shared-edge readout. Certification checks and restricts the continuous maps. Black arrows show construction flow; blue arrows supply observations to geometric readout. PDE and CAD icons illustrate native operations.}
\label{fig:methodschematic}
\end{figure*}
\begin{abstract}
\looseness=-1 Parametric surfaces provide continuous geometry and local coordinates for direct evaluation, differential queries, and flexible discretization. Reconstructing them from real images requires both accurate geometry and a valid network of patches. VoxelAtlas addresses general real scenes by first recovering a layout from unorganized MVS observations and then constructing shared parametric geometry on that layout. Geometric checks and local restriction yield an embedded, piecewise-regular network. On TNT, VoxelAtlas achieves an F-score of \OursF\%, \PointGain\ percentage points above the strongest compared backend with the same MVS input. Its DTU mean bidirectional distance is \OursCD\,mm. Controlled experiments show that layout substantially affects accuracy. We demonstrate geometric queries, CAD operations, and cross-patch computation directly on the reconstructed surfaces.
\end{abstract}
\input{sections/introduction.tex}
\input{sections/related.tex}

\input{sections/problem.tex}
\input{sections/method.tex}
\input{sections/experiments.tex}

\input{sections/discussion.tex}
\FloatBarrier
\label{main-text-end}
\section*{LLM Usage Statement}
GPT (OpenAI) was used to assist with related-work literature searches, figure-generation code, and software environment setup. The authors take responsibility for the final content and reported results.
\begingroup\small\input{references.tex}\endgroup\clearpage\appendix\onecolumn\begingroup\small\input{sections/supplement.tex}\endgroup\end{document}

%% file: numbers.tex
\newcommand{\OursF}{56.00}
\newcommand{\OursCD}{0.328}
\newcommand{\InputF}{57.50}

\newcommand{\BestRGBF}{50.75}
\newcommand{\RGBGain}{5.25}
\newcommand{\BestPointF}{44.99}
\newcommand{\PointGain}{11.01}

\newcommand{\OursTNTTime}{9.77}
\newcommand{\OursTNTSeconds}{586.29}
\newcommand{\OursTNTMonolithicTime}{9.24}
\newcommand{\OursTNTMaxBlockOverhead}{12.98}
\newcommand{\OursTNTMonolithicRAM}{22.54}
\newcommand{\OursTNTChunkedRAM}{18.95}
\newcommand{\OursTNTGPUPeak}{4.22}

%% file: sections/introduction.tex
\section{Introduction}
Reconstructing 3D scenes from real images provides an important foundation for geometric editing, design, and surface computation. Existing methods can recover complex scene geometry, but typically deliver point clouds or discrete meshes without directly providing local parametric coordinates and continuous maps for analytic surface operations. Parametric surfaces support direct geometric evaluation, differential queries, and flexible discretization. In complex, extensive indoor and outdoor scenes, a single parameter domain can rarely describe all the geometry. A network of many local patches is needed, together with their adjacency and shared boundaries.

Simply producing many local patches is not enough for satisfactory surface reconstruction. General-scene surface reconstruction must both handle diverse, complex scenes and produce a geometrically valid surface as a whole. Parametric reconstruction has the same requirements, but meeting them is more difficult. Existing parametric methods mainly address individual shapes despite their different technical approaches. For example, Eck and Hoppe~\cite{eckhoppe1996} and Guo~\cite{guo1997splines} first recover an intermediate surface from points, then establish parameter domains and fit continuous surfaces; ParSeNet, BPNet, and LAST~\cite{parsenet,bpnet,last} construct parametric surfaces through local decomposition and fitting. Fewer studies extend parametric representations to scene scale. MASH~\cite{mash} demonstrates parametric fitting in indoor scenes, while MAtCha~\cite{matcha2025} reconstructs general real scenes using parameterized charts and ultimately extracts a surface mesh. Methods that directly construct parametric surface networks across diverse, complex real scenes remain limited.

Surface validity poses a separate difficulty. Surface reconstruction generally targets a two-dimensional manifold and must also address degeneracy, self-intersection, and boundary connectivity~\cite{huang2024survey,schaefer2007mdc,campen2010intersections}. In a network of many local patches, independently fitting patches or coordinating neighboring boundaries with soft constraints makes it difficult to guarantee that the assembled surface meets these requirements; parametric methods that establish valid topology primarily target individual models. Methods addressing both diverse, complex scenes and geometrically valid parametric networks therefore remain very limited.

Even when parametric surfaces satisfying these requirements can be constructed, recovering them from real images poses another difficulty. A few methods attempt to reconstruct parametric geometry directly from images~\cite{pix2surf,drpg,brepgaussian}, but their applicability to complex real scenes remains limited. More parametric methods take an existing point cloud or surface as input, while obtaining sufficiently accurate, dense scene observations from real images is itself challenging. Recent multi-view stereo (MVS) methods can recover high-quality dense point clouds of complex real scenes from calibrated images, so we use fused MVS points as geometric input. These points, however, provide only discrete positions, without local parameter domains, adjacency, or shared boundaries. They still contain local scatter, missing observations, and spatially coherent offsets. Directly meshing observed points can retain local scatter, while estimating a continuous field before extracting a surface can introduce additional errors in geometric position and connectivity. Constructing parametric surfaces from real observations therefore requires recovering the missing surface layout while preserving the input's geometric accuracy as far as possible.

\looseness=-1 For parametric surfaces composed of many local patches, a key first step is to recover the \emph{surface layout}: which local parameter domains participate, how they adjoin, and which boundaries and vertices are shared entities. Once this layout is fixed, observations determine each patch's shape in 3D. This separates surface connectivity recovery from local geometry fitting. We therefore investigate whether the layout can be recovered directly from real observations without a pre-reconstructed intermediate surface and used to construct high-accuracy parametric geometry.

\looseness=-1 We propose VoxelAtlas, an observation-driven, layout-first strategy with two construction stages. First, VoxelAtlas proposes quadrilateral patches from local point distributions on a sparse voxel grid. It prioritizes observation coverage when selecting compatible patches under edge-incidence and orientation constraints, and separates vertex fans to establish a combinatorial manifold layout. Observation support guides patch selection, while combinatorial constraints determine which patches can coexist and how they connect, without relying on geometry estimated from an intermediate surface. Second, local observations locate patch corners and guide the fitting of biquadratic B\'ezier controls on the fixed layout. Shared edge controls are used to construct continuous parametric geometry with exact common boundaries. Finally, geometric checks and local restriction produce an embedded, piecewise-regular parametric surface network without unintended intersections.

\looseness=-1 Comparisons using a common candidate space and the same geometry construction show marked accuracy differences between layouts derived from different connectivity evidence. The choice of surface layout therefore substantially affects reconstruction accuracy, and recovering a high-quality layout from observations is an important part of accurate surface reconstruction. On seven TNT scenes, VoxelAtlas achieves an F-score of \OursF\%, \PointGain\ percentage points above UNDC, the strongest compared backend with the same MVS input. On DTU, it achieves a mean bidirectional distance of \OursCD\,mm. We also evaluate the method across multiple MVS sources and large real scenes and demonstrate geometric queries, CAD operations, and cross-patch computation on native parametric surfaces.

Our contributions are as follows.
\begin{itemize}
\item \looseness=-1 \textbf{Valid scene-scale parametric surface reconstruction with VoxelAtlas.} It reconstructs parametric surface networks for diverse, complex scenes directly from real MVS point clouds, jointly providing high geometric accuracy, explicit topological connectivity, and geometric validity.
\item \looseness=-1 \textbf{A layout-first, two-stage parametric surface construction strategy.} We first recover the surface layout and connectivity directly from unorganized observations, then construct continuous parametric geometry on the fixed layout. The strategy separates recovery of surface layout from local fitting, avoids dependence on a pre-reconstructed intermediate surface, and supports different parametric surface representations.
\item \looseness=-1 \textbf{Systematic experimental analysis and validation.} Crossed layout--geometry experiments demonstrate the importance of layout choice for reconstruction accuracy, while comparisons of surface representations show that the same layout supports different parametric surfaces. Same-input baseline comparisons, structural ablations, experiments across MVS sources, and large-scene tests validate the method's accuracy, validity, and practical use.
\end{itemize}

%% file: sections/related.tex
\section{Related Work}
\subsection{Image-based 3D reconstruction}
Image-based 3D reconstruction offers several routes to acquiring real-scene geometry. Multi-view stereo (MVS) estimates depth through cross-view matching and fuses depth maps into dense point clouds. MVSNet~\cite{mvsnet}, CasMVSNet~\cite{casmvsnet}, PatchmatchNet~\cite{patchmatchnet}, and MVSFormer++~\cite{mvsformerpp} improve depth-estimation accuracy and generalization. Geometric priors and confidence-aware refinement offer further ways to estimate MVS depth~\cite{acmmp,casdiffmvs,hpmmvs}. Fused clouds provide discrete observations of surface positions for subsequent surface reconstruction.

\looseness=-1 Other methods optimize scene representations directly from multiview images. NeuS~\cite{neus} and VolSDF~\cite{volsdf} recover surfaces using neural implicit fields, which can also be constrained by multi-view geometry, depth maps, or point observations~\cite{fu2022geoneus,su2025psdf,zhang2025pgneus}. 3D Gaussian Splatting~\cite{gs3d} and geometry-reconstruction methods including 2DGS~\cite{gs2d}, PGSR~\cite{pgsr}, RaDe-GS~\cite{radegs}, QGS~\cite{qgs}, GVGS~\cite{gvgs}, and AmbiSuR~\cite{ambisur} optimize scene geometry through explicit Gaussian representations; GOF~\cite{gof}, MILo~\cite{milo}, and CoMe~\cite{come} further address mesh extraction or optimization. Feed-forward reconstructors also predict Gaussian primitives from multiple views~\cite{yi2024mvgamba}. Other representations include the sparse voxels of SVRaster~\cite{svraster} and GeoSVR~\cite{geosvr}, and the triangle or mesh primitives of Triangle Splatting~\cite{trianglesplatting} and MeshSplatting~\cite{meshsplatting}.

\subsection{Surface reconstruction from point clouds}
\looseness=-1 Point-cloud surface reconstruction primarily follows direct meshing or continuous-field reconstruction. BPA~\cite{bpa}, GP3~\cite{gp3}, GreedyDelaunay~\cite{greedydelaunay}, PointTriNet~\cite{pointtrinet}, and Scale-space~\cite{scalespace} construct meshes from observed points. OpenMVS~\cite{openmvs} targets mesh generation and refinement for MVS scenes. Screened Poisson~\cite{spsr}, FSSR~\cite{fssr}, NKSR~\cite{nksr}, NoKSR~\cite{noksr}, and related methods~\cite{poco,raylet,sdfdro,dwg} recover surfaces through continuous fields. Some POCO~\cite{poco} experiments add synthetic Gaussian noise to samples from ideal surfaces to study reconstruction under noisy observations. Direct meshing can retain local scatter, while field estimation and extraction affect both surface position and connectivity.

Marching Cubes~\cite{mc} and Dual Contouring~\cite{dc} establish mesh connectivity from local field configurations. NDC~\cite{ndc} uses grid-corner signs to determine connectivity, while UNDC can predict edge crossings directly from point clouds. Both construct meshes using Dual Contouring rules. Related work also studies surface extraction from occupancy and unsigned distance~\cite{odc,meshudf,dualmesh} and the construction of manifold surfaces from triangle collections~\cite{manifoldplus}.

Point-to-quad reconstruction has also been studied. Li et al.~\cite{li2011quad} construct quad-dominant meshes through global parameterization. Bukenberger and Lensch~\cite{bukenberger2018quad} hierarchically connect proxy vertices to construct closed manifold quad meshes. Point2Quad~\cite{point2quad} predicts candidate quadrilateral faces and post-processes them. These methods target the final quadrilateral discretization.

VoxelAtlas constructs the surface layout directly from observations and separates surface connectivity from the choice of local geometric representation. The same VoxelAtlas layout supports several local parametric representations with similar reconstruction accuracy.

\subsection{Parametric surface reconstruction}
\looseness=-1 Existing studies recover parametric surfaces from point clouds, meshes, or images in different ways. Eck and Hoppe~\cite{eckhoppe1996} construct quadrilateral parameter domains from a triangle mesh, and Guo~\cite{guo1997splines} recovers surface structure with a 3D $\alpha$-shape. ParSeNet~\cite{parsenet}, BPNet~\cite{bpnet}, and NURBSFit~\cite{nurbsfit2026} decompose and fit surfaces from point clouds, while LAST~\cite{last} stitches locally fitted T-splines into a continuous surface. Image-driven approaches include Pix2Surf~\cite{pix2surf} and DRPG~\cite{drpg}, as well as BrepGaussian~\cite{brepgaussian} and GeoTopoBRep~\cite{geotopobrep} for CAD surface and topology reconstruction.

\looseness=-1 Some studies extend parametric modeling to scene scale. Nguatem and Mayer~\cite{nguatem2017urban} fit polyhedral buildings and NURBS terrain; Dimitrov and Golparvar-Fard~\cite{dimitrov2015segmentation} and Ochmann et al.~\cite{ochmann2016building} recover parametric models using building components or indoor structure. MASH~\cite{mash} fits local parametric surfaces to indoor scenes and constrains neighboring patches with a boundary continuity loss; SuperDec~\cite{superdec2025} uses instance segmentation to fit scene-scale superquadrics. ParseMVS~\cite{parsemvs} optimizes local surfaces over primitive parameter domains, and MAtCha~\cite{matcha2025} aligns parameterized charts across views and ultimately extracts a scene mesh.

%% file: sections/problem.tex
\section{Method}\label{sec:method}\label{sec:problem}
VoxelAtlas reconstructs parametric surfaces from real images by first obtaining dense 3D observations, then recovering surface domains, connectivity, and continuous geometry. We use fused multi-view stereo (MVS) points, as depth estimation through cross-view matching and fusion provides observations that directly constrain surface positions. In contrast, Gaussian splatting primarily optimizes rendering quality, and its Gaussian centers may deviate from the surface when treated as points. Existing comparisons also report higher point-cloud accuracy for MVS~\cite{petrovska2025}.

Given calibrated images, existing MVS provides fused positions $X=(x_i)_{i=1}^{N}$, $x_i\in\mathbb R^3$. VoxelAtlas seeks an oriented combinatorial two-manifold domain with boundary $Q$ carrying an embedded, piecewise-regular parametric map
\begin{equation}
S:|Q|\to\mathbb R^3,\qquad S_q:[0,1]^2\to\mathbb R^3.
\label{eq:surface-map}
\end{equation}
Identified boundaries agree exactly, giving a globally $C^0$ network with explicit adjacency and local coordinates. The original fused observations $X$ support the proposal layout $Q_0$ and its direct geometry $S_0$; continuous certification retains $(Q,S)=(Q_{\rm safe},S_{\rm safe})$.

%% file: sections/method.tex
\subsection{Geometric Errors in MVS Observations}\label{sec:mvsgeometry}
Fused MVS point clouds result from depth estimation and multiview fusion, and their positions and local shapes can deviate from the true surface. We first measure their error structure to determine how layout recovery and local geometry construction should use these observations.

Across the tested MVS sources and scenes, we observe two recurring error patterns: local scatter and spatially coherent offsets. Dispersed local scatter affects geometric readout, whereas spatially continuous offsets may still exhibit consistent surface support. Even when local surface support remains present, local scatter needs to be attenuated, whereas the local response to observed positions must be preserved without worsening the positional error. We therefore examine thickness and positional offsets within regions of valid local support, leaving other issues such as missing observations outside this analysis.

\begin{figure}[t]\centering
\includegraphics[width=\columnwidth]{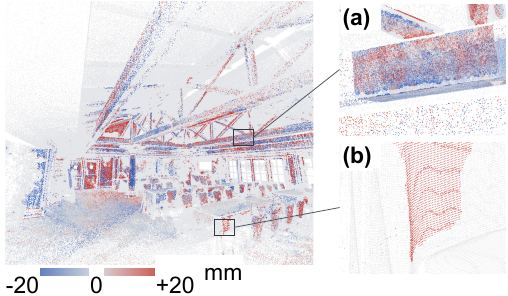}
\caption{\textbf{Measured MVS normal residuals on the Meetingroom reference scan.} For each GT point, correspondence uses the nearest projected footpoint within a 12\,mm radius in the GT tangent plane. Color shows the signed MVSFormer++ displacement along the GT normal. (a) Interleaved positive and negative residuals; (b) a spatially coherent, predominantly same-sign region. Both use a $\pm20$\,mm colour scale with saturated extremes; pale grey denotes unsupported correspondences. Geometry is the original GT scan; the colours characterize local residual patterns.}\label{fig:normalresiduals}
\end{figure}

\looseness=-1 Local scatter $W$ describes the thickness of a sampled sheet, whereas spatially coherent normal displacement $Z$ changes its location while potentially preserving local shape. For fixed observational support, translating a planar sheet changes its mean and leaves its covariance unchanged. Figure~\ref{fig:normalresiduals} illustrates these differing spatial patterns in real MVS observations.

\looseness=-1 Measurements across sixteen MVS sources comprise 80 TNT method--scene cases. After excluding gross acquisition failures and selecting valid pairs, 76 admit fixed-distance offset correlation, and all 76 correlations are positive, with median 0.938. On identical valid supports in 75 cases, split-sample plane-position differences have median spatial correlation $-0.010$, while within-sheet thickness has median correlation 0.614. Thickness and absolute offset have median per-case correlation 0.070. Appendix~\ref{app:realerrors} and Table~\ref{tab:realoffsets} give the measurement definitions, support selection, and case denominators.

\looseness=-1 These measurements show that local scatter and coherent positional offsets have different spatial structures in real MVS observations. Surface construction therefore needs to attenuate the propagation of local scatter into continuous geometry while preserving the local response to observed positions. It also needs to avoid propagating a regional offset into other accurately located regions through geometric estimation.

\subsection{Observation-supported Surface Domain}
A point cloud provides positions but no face adjacency or shared-boundary identities. If an intermediate surface estimate determines connectivity, its geometric errors can also enter the resulting layout. We instead recover the surface domain and its sharing identities directly from the observations, then construct geometry on those identities.

\looseness=-1 A voxel lattice organizes patches as uniform local geometric units, without requiring semantic components such as individual objects or buildings. The same local rules apply across scenes, and candidates can also be generated in spatial blocks. Occupied cells accumulate observation counts, centroids, and covariances. Four-cell rings around lattice edges provide local quadrilateral candidates, and common-neighborhood statistics establish sheet support. A locally supported, nonrecursive three-cell completion accommodates a missing corner. Spatial proximity alone does not determine whether a candidate is accepted.

Selection combines real-cell coverage with geometric quality under edge-incidence and orientation constraints. Newly covered real cells contribute to a candidate's priority, so accepting a face changes neighboring candidates' gains. Each edge has at most two incident faces, traversed in opposite directions. After selection, disconnected local face fans within one cell receive separate node identities, making vertex links paths or cycles. Thus, \textbf{the lattice defines the candidate connections, observations support individual candidate faces, and combinatorial constraints determine which faces can coexist}; their joint assembly forms a combinatorial two-manifold with boundary.

\looseness=-1 Lattice statistics, candidate support, and selection use the original fused observations $X$. Appendix~\ref{app:implementation} specifies the candidate predicates and dynamic selection rules (Algorithm~\ref{alg:domain}).

\looseness=-1 The frozen layout $Q_0$ records oriented face cycles, unique edges, fan-specific vertices, and boundary parameter reversal. Nodes belonging to different fans retain distinct identities even when their positions coincide; adjacent patches determine control-point correspondences from their shared edge and vertex identities. The layout establishes both the surface domain and boundary-sharing relations, and the geometry stage assigns positions to these fixed identities.

\subsection{Shared Parametric Surface Construction}
On the fixed layout $Q_0$, each face carries a biquadratic B\'ezier map
\begin{equation}
S_q(u,v)=\sum_{a,b=0}^{2}B_a^2(u)B_b^2(v)C_{q,ab},
\qquad (u,v)\in[0,1]^2.
\label{eq:bezier}
\end{equation}
Here $B_a^2$ is the quadratic Bernstein basis. The nine local controls reference the existing vertex, edge, and face identities of $Q_0$, so the layout already determines which controls adjacent patches share.

\looseness=-1 We first estimate normals from local observations and place each observed carrier at the lower median of observation coordinates along its normal fiber; virtual carriers use their three-cell completion positions. We then hold each face's four corners fixed and fit the XYZ positions of its four edge controls and face-center control with thin-plate regularization. These steps also address the different input-error patterns: normal-median placement attenuates the effect of local scatter $W$ on corner positions, and thin-plate regularization limits the fit's response to local fluctuations. For spatially coherent offsets $Z$, corners retain the observed positions of that region, and local fitting involves only the corresponding patch and its shared edges, avoiding displacement of other accurately located regions through global geometry re-estimation.

Different patches can produce different local fits for the same shared edge. Construction assigns one common control to each shared edge, followed by a conditional face-center update with edge controls fixed. Adjacent faces reference the same three boundary controls in reverse parameter order, so their complete quadratic boundary curves coincide exactly, giving exact $C^0$ boundary continuity.

Appendix~\ref{app:gram} gives the fitting and sharing rules; Appendix~\ref{app:dtuconfig} gives the DTU configuration. The resulting $(Q_0,S_0)$ is the raw surface network supplied to geometric certification.

\subsection{Certified Restriction}\label{sec:safety}
The constructed raw network undergoes continuous geometric checks. Whole-patch certificates check each patch's regularity and injectivity; permitted-contact certificates check whether potentially contacting patches meet along the shared boundaries or vertices prescribed by the layout. Whole original faces passing these checks form a certified core and retain their shared identities.

For regions that cannot be retained as whole faces, rectangular parameter windows and exact B\'ezier restriction recover locally supported extent that passes certification. Recovered windows receive independent boundary identities. Complete checks of all potentially contacting pairs in the retained union, edge incidence, vertex links, and orientation consistency produce $(Q_{\rm safe},S_{\rm safe})$: an embedded, piecewise-regular, globally $C^0$ surface network. Appendix~\ref{app:safety} gives the continuous predicates, complete patch-pair coverage, and acceptance rules.

\subsection{Large-scale Execution and Representation Flexibility}\label{sec:chunked}
\looseness=-1 VoxelAtlas reconstructs scenes containing tens to hundreds of millions of observations. Unpartitioned execution processes the complete scene directly; chunked execution establishes one global lattice, assigns each candidate to one core block, and gathers its local observations through overlapping halos. Global candidate selection and fan identities jointly determine shared controls, and complete certification covers cross-block contacts. Appendix~\ref{app:chunked} gives the block execution, and Table~\ref{tab:scalecomplete} reports the matched seven-scene comparison.

The layout defines connection identities and sharing relations, whereas geometric readout determines surface coefficients. The same layout can therefore support local parametric representations such as B\'ezier, B-spline, and Hermite surfaces. Exact basis conversion preserves the continuous map; changing the local primitive or geometric readout on fixed $Q$ can produce different geometry; tessellation discretizes the stored map. Reconstruction results for the different representations are given in Section~\ref{sec:representations}, and Appendix~\ref{app:output} describes the output operations.
\label{method-end}

%% file: sections/experiments.tex
\section{Experiments}\label{sec:experiments}

\subsection{Setup}\label{sec:setup}
\looseness=-1 Following 2DGS~\cite{gs2d}, we evaluate on the standard fifteen DTU scans~\cite{dtu} and extend the common six-scene TNT subset by including Church to cover all seven scenes in the official TNT training set~\cite{tnt}. Fixed-input surface backends use fused MVSFormer++~\cite{mvsformerpp} observations; TSDF directly fuses depth maps. VoxelAtlas uses an input-statistics-based rule to determine lattice spacing on TNT and DTU (Appendices~\ref{app:implementation}.1 and \ref{app:dtuconfig}); GT is used only for reconstruction evaluation and the observation-error measurements in Section~\ref{sec:mvsgeometry}. Repeated ablations, layout--geometry controls, and cross-source experiments use Barn, Caterpillar, Ignatius, Meetingroom, and Truck, since repeated MVS acquisition and evaluation on the larger Church and Courthouse scenes is costly. Complete reconstruction covers all seven TNT scenes. Table~\ref{tab:tntall} reports equally weighted TNT F-scores and DTU mean bidirectional distances for RGB-input systems and fixed-input backends. Appendix~\ref{app:evaluation} gives evaluation interfaces.

\subsection{Real-world Reconstruction and Fixed-input Comparison}
\begin{table}[t]\centering
\caption{\textbf{Dataset means and surface structure.} TNT: mean F-score (\%); DTU: mean bidirectional distance (mm). Groups follow input and intermediate representation. TSDF and MVSFormer++ are depth-fusion and input-point references. \rankLegend\ denote the top three within each benchmark; references are unranked. \propY: guaranteed with no observed violation; \propN: no guarantee. EM/VM/BM: edge/vertex/boundary manifoldness; O: orientability; SI: intersection freedom; Reg.: nondegeneracy. VoxelAtlas reports certified output. TNT per-scene scores and DTU per-scan results appear in Supplementary Tables~\ref{tab:tntscenes} and \ref{tab:dtuscans}.}\label{tab:tntall}\label{tab:rgbfull}\label{tab:backendfull}\label{tab:dtuall}\label{tab:dtufull}\label{tab:rgbdtu}
\begingroup\linespread{1}\fontsize{7.2}{8.1}\selectfont\setlength{\tabcolsep}{1.2pt}\renewcommand{\arraystretch}{0.98}
\resizebox{\columnwidth}{!}{\input{tables/benchmark_tnt.tex}}\endgroup
\end{table}

The RGB-to-certified-surface VoxelAtlas pipeline achieves \OursF\% F-score on TNT7 and \OursCD\,mm mean bidirectional distance on DTU15. On TNT, AmbiSuR has the highest mean among the compared image-based reconstruction methods at \BestRGBF\%, which VoxelAtlas exceeds by \RGBGain\ percentage points. With fixed fused MVSFormer++ points, VoxelAtlas exceeds the strongest compared backend, UNDC (\BestPointF\%), by \PointGain\ percentage points in TNT F-score, and reduces DTU bidirectional distance by 0.236\,mm (41.8\%) relative to the strongest compared backend, NKSR (0.564\,mm). Table~\ref{tab:tntall} summarizes TNT and DTU means; Supplementary Tables~\ref{tab:tntscenes} and \ref{tab:dtuscans} give TNT per-scene scores and DTU per-scan results, respectively.

\begin{figure*}[t]\centering\includegraphics[width=.80\textwidth]{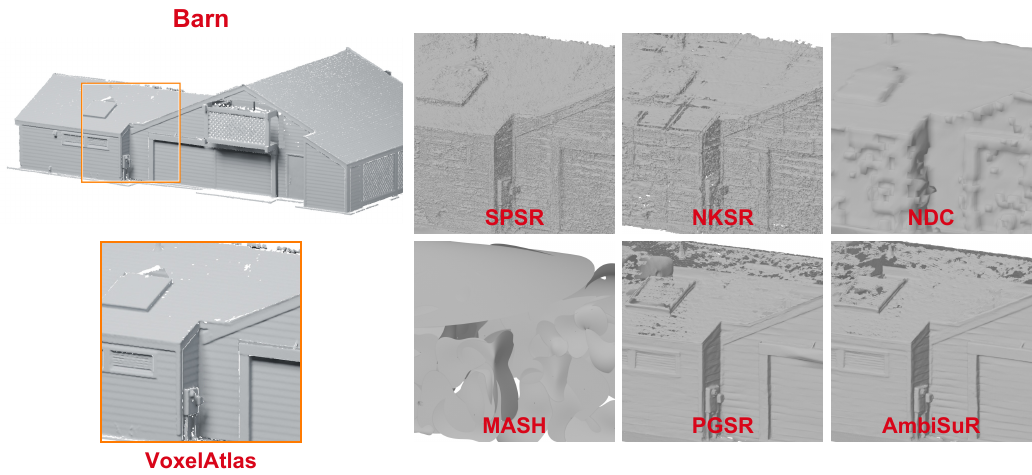}
\caption{\textbf{Scene geometry and local detail on Barn.} Insets show the indicated methods from matching local viewpoints; orange boxes locate the compared region in VoxelAtlas. The enlarged insets compare SPSR, NKSR, NDC, MASH, PGSR, and AmbiSuR. More visualizations are provided in Appendices~\ref{app:dtuconfig} (DTU), \ref{app:largeviews} (\emph{Additional large-environment visualizations}), and~\ref{app:comparisons} (\emph{Additional Reconstruction Comparisons}).}\label{fig:comparison}\end{figure*}

On TNT, the input MVS point cloud has an F-score of \InputF\%. Reconstructing continuous surfaces from the same observations, VoxelAtlas achieves \OursF\%, compared with 42.19\% for NKSR and 43.15\% for OpenMVS. Recovering a continuous surface from discrete observations is ill-posed: finitely many position samples do not uniquely determine surface geometry and connectivity, and geometric inference and approximation in reconstruction can introduce additional errors~\cite{berger2017survey,huang2024survey}. Figure~\ref{fig:comparison} compares reconstructions of Barn. In the shown region, VoxelAtlas generally recovers visibly cleaner geometry and clearer structural detail than the compared point-cloud-to-surface methods. Compared with the GS-based methods, some holes remain where the MVS observations are incomplete. Larger comparisons are provided in Appendix~\ref{app:comparisons}.

Among parametric surface methods, MASH~\cite{mash} and MAtCha~\cite{matcha2025} produce evaluable reconstructions on all seven TNT scenes and fifteen DTU scans, achieving TNT F-scores of 37.63\% and 30.97\% and DTU distances of 0.702 and 0.903\,mm, respectively. ParSeNet~\cite{parsenet} and BPNet~\cite{bpnet} mainly target primitive decomposition of individual shapes. Pix2Surf~\cite{pix2surf} has valid TNT scores on four scenes.

\looseness=-1 No runnable public implementation was available for Bukenberger and Lensch~\cite{bukenberger2018quad}, ParseMVS~\cite{parsemvs}, LAST~\cite{last}, or GeoTopoBRep~\cite{geotopobrep}; Point2Quad~\cite{point2quad} lacked public pretrained weights. DRPG~\cite{drpg} and BrepGaussian~\cite{brepgaussian} produce no evaluable surfaces on the 22 tested cases (Appendix~\ref{app:evaluation}.1).

The main evaluated baselines use released official implementations and retain their native inference and output procedures, apart from the stated input and block interfaces. NDC uses an SDF generated by SPSR and SDFGen from the common MVS points; UNDC uses its native point-cloud branch. BPNet's public inference interface uses 8,192 points per inference; we test whole-scene and spatially blocked inputs, reporting the blockwise result in Table~\ref{tab:tntall} and both configurations in Supplementary Table~\ref{tab:bpnetwhole}.

\looseness=-1 We also evaluate SPSR-based PPS, MeshToSS, DiffSubFit, Instant quad, Instant $\to$ PnS, QuadriFlow quad, QuadriFlow $\to$ PnS, and QuadWild (Supplementary Tables~\ref{tab:spsrpost}, \ref{tab:spsrquadtnt}, and~\ref{tab:spsrquaddtu}). Across sixteen MVS sources and five TNT scenes, all eighty VoxelAtlas outputs pass complete certification (Supplementary Table~\ref{tab:mvssources}).

\begin{figure}[t]
\centering
\includegraphics[width=\columnwidth]{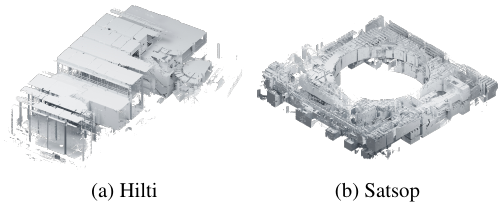}
\caption{\textbf{Large-scale VoxelAtlas reconstructions from terrestrial laser scans.} Left to right: (a) the construction site from Hilti--Oxford 2022~\cite{hilti2023}, $37.79\times59.93\times16.26$\,m, 1.34\,min; (b) Satsop from DARPA SubT Urban Beta~\cite{subturban2021}, $100.53\times93.29\times27.80$\,m, 26.92\,min. Dimensions are the input point clouds' axis-aligned bounding-box extents. Additional views and block execution are provided in Appendix~\ref{app:chunked} (Figure~\ref{fig:large-eight}).}
\label{fig:large-scenes}
\end{figure}

\subsection{Components and domain constraints}
\looseness=-1 The single-component controls fix the MVSFormer++ observations, lattice settings, support tests, ranking rules, and baseline geometry to those of the corresponding VoxelAtlas runs in Table~\ref{tab:tntall}. Each variant changes only the named component. Table~\ref{tab:components} shows that removing topology constraints, interpatch exclusion, or local certification introduces structural defects, intersections, or certificate failures, respectively. Full passes complete certification on all five scenes (Supplementary Table~\ref{tab:structural}).

\begin{table}[t]\centering
\caption{\textbf{Component ablations.} Full aggregates the Barn, Caterpillar, Ignatius, Meetingroom, and Truck cases of Table~\ref{tab:tntall}. $F$: mean F-score (\%); $V/E$: nonmanifold vertices/edges; $O$: inconsistent orientation components; $I_s$: scenes with certified interpatch intersections; $U_\ell$: faces without whole-patch regularity/injectivity certificates. Counts sum over scenes. Full, Cell centroids, and Core pass complete certification. Supplementary Table~\ref{tab:structural} gives per-scene results.}\label{tab:components}

\begingroup\footnotesize\setlength{\tabcolsep}{1.8pt}
\resizebox{\columnwidth}{!}{\input{tables/components.tex}}\endgroup
\end{table}

We also scale the default lattice spacing $H_0$ by 0.8 and 1.2 on the five-scene set. Mean F-score is 60.18\%, 60.03\%, and 59.59\% at $0.8H_0$, $H_0$, and $1.2H_0$, respectively, while the total certified patch count changes approximately in proportion to $H^{-2}$. Supplementary Table~\ref{tab:gridspacing} gives per-scene results.

\subsection{Layout and Geometry Operators}\label{sec:layoutgeometry}
\looseness=-1 Table~\ref{tab:paths} crosses layout evidence and geometry operators under a common candidate carrier set and the same construction, certification, and evaluation protocols. With VoxelAtlas geometry construction fixed, the listed layouts yield five-scene mean F-scores of 39.34\%--60.03\%; the strongest alternative layout, UNDC-edge, scores 53.59\%, while the VoxelAtlas layout scores 60.03\%. With the VoxelAtlas layout fixed, Centroid, KDE, Joint, and VoxelAtlas geometry construction score 56.32\%, 59.25\%, 58.79\%, and 60.03\%, respectively. The crossed comparison shows that layout selection substantially affects reconstruction accuracy, and geometry fitting on a poorer layout has difficulty closing this gap.

\begin{table}[t]\centering
\caption{\textbf{Layout and geometry operators.} Equally weighted final-surface F-score (\%) across five scenes. Rows indicate candidate-layout evidence sources, and columns indicate geometry operators on a fixed layout. Appendix~\ref{app:controls} defines Centroid, KDE, and joint fitting; Ours (geometry) uses the geometry construction in Appendix~\ref{app:gram}. Supplementary Table~\ref{tab:pathsdetails} gives per-scene results.}\label{tab:paths}

\begingroup\footnotesize\setlength{\tabcolsep}{2.6pt}
\resizebox{\columnwidth}{!}{\input{tables/connectivity.tex}}\endgroup
\end{table}

\subsection{Real-observation geometry readout}\label{sec:realgeometry}
We perturb complete real MVS inputs and measure reconstruction responses on frozen local subsets in five scenes. For independent Gaussian scatter $W$ with 3\,mm total displacement RMS, the input's normal projection has RMS 1.672--1.752\,mm, whereas the surface response is 0.291--0.624\,mm. For coherent sinusoidal and Mat\'ern-type normal displacements $Z$, transport error is 0.125--0.503\,mm; all reported gain intervals lie within $[0.9,1.1]$, with at most 1.41 percentage points of coverage loss. These local measurements show attenuated scatter response together with approximately preserved coherent normal displacement. Appendix~\ref{app:realgeometry} provides the perturbation settings, evaluation criteria, and per-scene results.

\subsection{Surface Representations}\label{sec:representations}
On five TNT scenes, B\'ezier, quadratic B-spline, and biquadratic Hermite surfaces constructed from the same observations and layouts achieve mean F-scores of 60.03\%, 60.13\%, and 60.13\%, respectively. These results demonstrate that the recovered layout supports different parametric representations (Appendix~\ref{app:representations}, Table~\ref{tab:basisscenes}).

\subsection{Local Uses of Native Parametric Surfaces}\label{sec:nativeops}
\looseness=-1 We demonstrate native surface operations on a connected B\'ezier region of Courthouse (Figure~\ref{fig:overview}). Boundary-fixed and four-handle edits satisfy their constraints while preserving shared-edge agreement and the outer boundary. CAD trimming retains a target 15\% subregion with 0.14\% area error and produces ten valid extrudable faces. Using the analytic surface metric, we perform an 841-DoF cross-patch scalar solve and no-flux diffusion on the reconstructed connectivity. Diffusion conserves total quantity while decreasing discrete energy. Appendix~\ref{app:nativeops} gives protocols and numerical checks.

\subsection{Scalability and Runtime}\label{sec:scalability}
Figure~\ref{fig:large-scenes} shows large construction-site and industrial inputs beyond the TNT benchmark. Using 10 CPU cores of an Intel Xeon Platinum 8470Q and an RTX 4080 SUPER, chunked reconstruction averages \OursTNTTime\ minutes across the seven TNT scenes. Peak RAM and VRAM are \OursTNTChunkedRAM\,GiB and \OursTNTGPUPeak\,GiB, respectively (Appendix~\ref{app:scalability}).

%% file: tables/benchmark_tnt.tex
\begin{tabular}{@{}lcrrccccccc@{}}\toprule
Method & Year & TNT $\uparrow$ & DTU $\downarrow$ & $C^0$ & EM & VM & BM & O & SI & Reg.\\\midrule
\multicolumn{11}{@{}l}{\textbf{Depth-map fusion reference}}\\[2pt]
TSDF~\cite{tsdf} & 1996 & 44.50 & 0.688 & \propY & \propN & \propN & \propN & \propN & \propN & \propN\\
\midrule
\multicolumn{11}{@{}l}{\textbf{Point-cloud-to-surface benchmark}}\\[2pt]
MVSFormer++~\cite{mvsformerpp} & 2024 & 57.50 & 0.305 & \propN & \propN & \propN & \propN & \propN & \propN & \propN\\
\multicolumn{11}{@{}l}{\textit{Parametric primitives}}\\[-1pt]
\rowcolor{oursTint}
\textbf{VoxelAtlas} & \textbf{ours} & \rankFirst{56.00} & \rankFirst{0.328} & \propY & \propY & \propY & \propY & \propY & \propY & \propY\\
ParSeNet~\cite{parsenet} & 2020 & 7.61 & 7.019 & \propN & \propN & \propN & \propN & \propN & \propN & \propN\\
BPNet~\cite{bpnet} & 2023 & 2.80 & 2.560 & \propN & \propN & \propN & \propN & \propN & \propN & \propN\\
MASH~\cite{mash} & 2025 & 37.63 & 0.702 & \propN & \propN & \propN & \propN & \propN & \propN & \propN\\
\multicolumn{11}{@{}l}{\textit{Implicit fields}}\\[-1pt]
SPSR~\cite{spsr} & 2013 & 39.48 & 1.292 & \propY & \propY & \propY & \propY & \propY & \propN & \propN\\
NKSR~\cite{nksr} & 2023 & 42.19 & \rankSecond{0.564} & \propY & \propN & \propN & \propN & \propN & \propN & \propN\\
NoKSR~\cite{noksr} & 2025 & 35.34 & 1.417 & \propY & \propN & \propN & \propN & \propN & \propN & \propN\\
SDF-DRO~\cite{sdfdro} & 2025 & 16.73 & 1.320 & \propY & \propN & \propN & \propN & \propN & \propN & \propN\\
RayletDF~\cite{raylet} & 2025 & 8.27 & 4.400 & \propY & \propN & \propN & \propN & \propN & \propN & \propN\\
DWG~\cite{dwg} & 2025 & 27.77 & 1.720 & \propY & \propN & \propN & \propN & \propN & \propN & \propN\\
FSSR~\cite{fssr} & 2014 & 39.40 & 0.607 & \propY & \propN & \propN & \propN & \propN & \propN & \propN\\
\multicolumn{11}{@{}l}{\textit{Grid crossing codes}}\\[-1pt]
NDC~\cite{ndc} & 2022 & 31.63 & 0.745 & \propY & \propN & \propN & \propN & \propN & \propN & \propN\\
UNDC~\cite{ndc} & 2022 & \rankSecond{44.99} & 0.703 & \propY & \propN & \propN & \propN & \propN & \propN & \propN\\
\multicolumn{11}{@{}l}{\textit{Delaunay complex}}\\[-1pt]
OpenMVS~\cite{openmvs} & softw. & \rankThird{43.15} & 0.723 & \propY & \propY & \propY & \propY & \propY & \propN & \propN\\
Scale-space~\cite{scalespace} & 2011 & 42.70 & 0.571 & \propY & \propN & \propN & \propN & \propN & \propN & \propN\\
GreedyDelaunay~\cite{greedydelaunay} & 2004 & 37.25 & 0.704 & \propY & \propY & \propY & \propY & \propY & \propY & \propY\\
\multicolumn{11}{@{}l}{\textit{Triangle complex}}\\[-1pt]
BPA~\cite{bpa} & 1999 & 32.04 & 0.577 & \propY & \propY & \propY & \propY & \propY & \propY & \propY\\
GP3~\cite{gp3} & 2009 & 35.44 & \rankThird{0.569} & \propY & \propN & \propN & \propN & \propN & \propN & \propN\\
\midrule
\multicolumn{11}{@{}l}{\textbf{Image-to-surface benchmark}}\\[2pt]
\multicolumn{11}{@{}l}{\textit{Gaussian primitives}}\\[-1pt]
3DGS~\cite{gs3d} & 2023 & 5.63 & 1.881 & \propY & \propN & \propN & \propN & \propN & \propN & \propN\\
2DGS~\cite{gs2d} & 2024 & 29.96 & 0.881 & \propY & \propN & \propN & \propN & \propN & \propN & \propN\\
PGSR~\cite{pgsr} & 2025 & 45.70 & 0.637 & \propY & \propN & \propN & \propN & \propN & \propN & \propN\\
RaDe-GS~\cite{radegs} & 2026 & 45.89 & 0.598 & \propY & \propN & \propN & \propN & \propN & \propN & \propN\\
QGS~\cite{qgs} & 2025 & 47.14 & 0.549 & \propY & \propN & \propN & \propN & \propN & \propN & \propN\\
GVGS~\cite{gvgs} & 2026 & 44.01 & \rankSecond{0.491} & \propY & \propN & \propN & \propN & \propN & \propN & \propN\\
AmbiSuR~\cite{ambisur} & 2026 & \rankFirst{50.75} & \rankFirst{0.471} & \propY & \propN & \propN & \propN & \propN & \propN & \propN\\
\multicolumn{11}{@{}l}{\textit{Gaussian + scalar field}}\\[-1pt]
GOF~\cite{gof} & 2024 & 40.94 & 1.127 & \propY & \propY & \propN & \propN & \propY & \propN & \propN\\
MILo~\cite{milo} & 2025 & 41.93 & 0.710 & \propY & \propY & \propN & \propN & \propY & \propN & \propN\\
CoMe~\cite{come} & 2026 & \rankThird{47.22} & 1.255 & \propY & \propY & \propN & \propN & \propY & \propN & \propN\\
\multicolumn{11}{@{}l}{\textit{Sparse voxels}}\\[-1pt]
SVRaster~\cite{svraster} & 2025 & 32.68 & 0.746 & \propY & \propN & \propN & \propN & \propN & \propN & \propN\\
GeoSVR~\cite{geosvr} & 2025 & \rankSecond{49.44} & \rankThird{0.540} & \propY & \propN & \propN & \propN & \propN & \propN & \propN\\
\multicolumn{11}{@{}l}{\textit{Triangle / mesh}}\\[-1pt]
Triangle Splatting~\cite{trianglesplatting} & 2026 & 23.90 & 1.552 & \propN & \propN & \propN & \propN & \propN & \propN & \propN\\
MeshSplatting~\cite{meshsplatting} & 2026 & 18.62 & 1.669 & \propY & \propN & \propN & \propN & \propN & \propN & \propN\\
\multicolumn{11}{@{}l}{\textit{Parametric charts}}\\[-1pt]
MAtCha~\cite{matcha2025} & 2025 & 30.97 & 0.903 & \propY & \propN & \propN & \propN & \propN & \propN & \propN\\
Pix2Surf + SfM~\cite{pix2surf} & 2020 & Fail & 8.378 & \propN & \propN & \propN & \propN & \propN & \propN & \propN\\
\bottomrule\end{tabular}

%% file: tables/components.tex
\begin{tabular}{lrrrrrr}\toprule
Variant & $F\uparrow$ & $V\downarrow$ & $E\downarrow$ & $O\downarrow$ & $I_s\downarrow$ & $U_\ell\downarrow$\\\midrule
\textbf{Full} & 60.03 & 0 & 0 & 0 & 0/5 & 0\\
Cell centroids & 56.18 & 0 & 0 & 0 & 0/5 & 0\\
\shortstack[l]{w/o combinatorial\\constraints} & 60.45 & 1,704,553 & 330,567 & 1,404 & 0/5 & 0\\
w/o pair test & 60.86 & 0 & 0 & 0 & 5/5 & 0\\
w/o local test & 60.01 & 0 & 0 & 0 & 0/5 & 661,685\\
Before safety & 60.85 & 0 & 0 & 0 & 5/5 & 2,352,620\\
Core only & 57.83 & 0 & 0 & 0 & 0/5 & 0\\
\bottomrule\end{tabular}

%% file: tables/connectivity.tex
\begin{tabular}{lrrrr}\toprule
Layout & Centroid & KDE & Joint & Ours (geometry)\\\midrule
TSDF-sign & 50.96 & 50.14 & 48.92 & 51.20\\
NKSR-sign & 48.14 & 48.63 & 47.32 & 51.44\\
UNDC-edge & 50.03 & 50.25 & 49.10 & 53.59\\
Ball-union & 35.71 & 42.58 & 43.34 & 44.77\\
Voxel-occupancy boundary & 28.64 & 35.80 & 37.27 & 39.34\\
Ours layout & 56.32 & 59.25 & 58.79 & 60.03\\
\bottomrule\end{tabular}

%% file: sections/discussion.tex
\section{Conclusion}
\looseness=-1 VoxelAtlas recovers manifold surface layouts directly from real MVS observations, then constructs shared parametric geometry and certifies embedded, piecewise-regular networks. Fixed-input comparisons demonstrate reconstruction accuracy, crossed experiments establish the importance of layout, and native surface operations show the practical use of these networks.

%% file: references.tex
\bibliographystyle{ieeenat_fullname}
\bibliography{references}

%% file: sections/supplement.tex
\section*{Supplementary Material}
Sections A--B specify the proposal layout $Q_0$ and its direct shared-control geometry $S_0$. Subsequent sections give the experimental evidence and output operations. Section~\ref{app:safety} specifies certified restriction and the final output conditions.
\input{sections/implementation.tex}
\section{Shared Parametric Surface Construction}\label{app:gram}
The fixed domain $Q_0$ determines all control identities. This stage assigns positions and shared polynomial coefficients directly from the original fused observations $X$. We describe normal-fiber placement, fixed-corner five-control fitting, and control sharing below. Appendix~\ref{app:dtuconfig} gives the DTU evaluation configuration. An empty domain returns an empty network.

\subsection{Normal-fiber node placement}\label{app:fibers}
For each real carrier $c$, let $\mu_c$ be its observation centroid and $n_c$ its locally supported PCA normal. Gather observations in the cylinder
\begin{equation}
 \mathcal F_c=\{x:\ |n_c^\top(x-\mu_c)|\leq3H,\quad
 \|(I-n_cn_c^\top)(x-\mu_c)\|<H/2\}.
\end{equation}
Normals use the $3\times3\times3$ cell neighborhood. For axial coordinates $t_j=n_c^\top(x_j-\mu_c)$ in sorted order, use the lower median $t_{(\lfloor(m-1)/2\rfloor)}$ with zero-based indexing and set
\begin{equation}v_c=\mu_c+\operatorname{med}_{\rm lower}(t_j)n_c.\end{equation}
The canonical normal sign is fixed by its largest-magnitude component. An invalid normal or empty fiber retains the centroid. Separate fans in one carrier start at the same position but keep different node identities. Virtual-node positions are obtained from the retained nonrecursive completion predictions. Geometry is transformed back to the reconstruction coordinate frame before export and certification.

\subsection{Fixed corners and local five-control fitting}
For the ordered corners $(v_{00},v_{10},v_{11},v_{01})$ of a face, initialize
\begin{equation}
 C^{\rm init}_{2i,2j}=v_{ij},\quad
 C^{\rm init}_{1,2j}=(v_{0j}+v_{1j})/2,\quad
 C^{\rm init}_{2i,1}=(v_{i0}+v_{i1})/2,\quad
 C^{\rm init}_{1,1}=\tfrac14\sum_{i,j\in\{0,1\}}v_{ij}.
\label{eq:bilinearinit}
\end{equation}
These coefficients define the bilinear initialization $S_q^{\rm init}$. The fit holds the four corners fixed and updates the five controls indexed by $\mathcal I=((0,1),(1,2),(2,1),(1,0),(1,1))$. Their displacements form $D_q\in\mathbb R^{5\times3}$, with all three spatial coordinates variable.

The observation set is drawn from the available real carrier cells of the four corners. Each carrier is visited once per face, retaining all its original observations. Let $c_q=S_q^{\rm init}(1/2,1/2)$ and $T_q=[\partial_u S_q^{\rm init}\ \partial_v S_q^{\rm init}]_{(1/2,1/2)}$. A fixed affine projection gives
\begin{equation}
 \begin{pmatrix}u_j-1/2\\v_j-1/2\end{pmatrix}
 =(T_q^\top T_q)^{-1}T_q^\top(x_j-c_q).
\end{equation}
Retain observations with $(u_j,v_j)\in(0,1)^2$. A degenerate tangent chart supplies no local correspondences. These associations use the initialization and remain fixed throughout fitting.

Let $\phi_\ell(u,v)=B_a^2(u)B_b^2(v)$ for $(a,b)=\mathcal I_\ell$, and $\Delta S_q=\sum_{\ell=1}^5\phi_\ell d_{q,\ell}$. For $n_q$ admitted observations, minimize
\begin{equation}
 \frac1{n_q}\sum_{j=1}^{n_q}\|S_q^{\rm init}(u_j,v_j)+\Delta S_q(u_j,v_j)-x_j\|^2
 +\lambda\int_{[0,1]^2}\!\left(\|\Delta S_{q,uu}\|^2+2\|\Delta S_{q,uv}\|^2+\|\Delta S_{q,vv}\|^2\right)\,du\,dv,
 \qquad\lambda=1.
 \label{eq:five-control-objective}
\end{equation}
The regularizer acts on displacement from the initialization. Define $\Phi_{j\ell}=\phi_\ell(u_j,v_j)$ and $Y_{j,:}=x_j-S_q^{\rm init}(u_j,v_j)$. The fixed thin-plate matrix and local system are
\begin{equation}
 K_{\rm tp}=\frac1{45}\begin{pmatrix}
 328&-32&-32&-32&-56\\
 -32&328&-32&-32&-56\\
 -32&-32&328&-32&-56\\
 -32&-32&-32&328&-56\\
 -56&-56&-56&-56&352
 \end{pmatrix},\qquad
 M_q=\frac{\Phi^\top\Phi}{n_q}+\lambda K_{\rm tp},\qquad
 b_q=\frac{\Phi^\top Y}{n_q},\qquad M_qD_q=b_q.
 \label{eq:five-control-system}
\end{equation}
One $5\times5$ Cholesky factorization solves the three XYZ right-hand sides. With no admitted observations, the data term is zero and the displacement proposal is zero. The fit scans the original carrier observations without subsampling or GT targets.

\subsection{Shared quadratic edges and conditional centers}
An edge is identified by the unordered pair of its global fan-node identities. For an edge $e$ with incident faces $\mathcal F(e)$, the local fits propose controls $\widehat C_{q,e}$. Assign one canonical coefficient
\begin{equation}
 C_e=\frac1{|\mathcal F(e)|}\sum_{q\in\mathcal F(e)}\widehat C_{q,e}.
\end{equation}
A boundary edge retains its single proposal; an interior edge takes the arithmetic mean of its two proposals. Every incident face references the same stored value. With these four edge controls fixed, update the center displacement using the already assembled local system:
\begin{equation}
 d_{q,5}=\frac{b_{q,5}-\sum_{\ell=1}^4M_{q,5\ell}d_{q,\ell}}{M_{q,55}},\qquad
 C_{q,11}=C^{\rm init}_{q,11}+d_{q,5}.
\end{equation}
This is one local fitting pass, one edge consensus, and one conditional center update. The common endpoints and middle coefficient define the same quadratic edge curve on both incident faces, with $t\mapsto1-t$ for reversed traversal. The fitted network $S_0$ is then passed to complete continuous certification and exact restriction. With fixed five-dimensional systems, fitting and sharing take expected $O(N_{\rm visit}+|F|+|E|)$ time for the visited observation--face pairs and layout entities. The centroid, KDE, and joint-fit operators in Appendix~\ref{app:controls} remain separate geometry controls.

\section{Surface Export and Evaluation}\label{app:evaluation}
All quantitative TNT comparisons use the same scene crop, alignment, distance tolerance, and F-score protocol. For VoxelAtlas and its layout--geometry controls, patch maps are sampled with per-patch budgets based on the original observation counts at their carriers, followed by 2\,mm voxel-centroid merging. Other parametric methods are converted to evaluation point clouds through their corresponding output interfaces and evaluated under the same TNT protocol. DTU uses its standard evaluator.

\begin{table}[!htbp]\centering\begingroup\linespread{1}\fontsize{8}{9.3}\selectfont\setlength{\tabcolsep}{3.0pt}\renewcommand{\arraystretch}{1.02}
\input{tables/benchmark_tnt_details.tex}\endgroup
\caption{\textbf{Complete TNT7 reconstruction results.} Per-scene F-score (\%) and equally weighted means correspond to main-text Table~\ref{tab:tntall}. \rankLegend\ denote the top three within each benchmark; references are unranked.}\label{tab:tntscenes}\end{table}

\subsection{Baseline input interfaces}
The main comparison uses the authors' released implementations. Image methods receive benchmark images and cameras, and point-cloud backends receive fused MVS observations through their native interfaces. NDC receives the scalar field obtained by SPSR and SDFGen from the common MVS observations. UNDC uses its native point-cloud branch. For 3DGS, surface geometry is extracted through TSDF fusion. Pix2Surf uses the released car/plain five-view weights and native chart readout. The evaluator returned no valid score on Church, Courthouse, and Meetingroom. The valid scores for Barn, Caterpillar, Ignatius, and Truck are displayed to two decimals.

\begin{table}[H]\centering\footnotesize\setlength{\tabcolsep}{5pt}
\input{tables/bpnet_whole_scene.tex}
\caption{\textbf{Whole-scene and blockwise BPNet.} $F$ is F-score (\%). The main benchmark reports the blockwise result.}\label{tab:bpnetwhole}
\end{table}

\paragraph{Direct quad reconstruction baselines.}
The \href{https://www.bukenberger.net/publications.html}{publication page} for Bukenberger and Lensch~\cite{bukenberger2018quad} provides the paper and example results, but we found no runnable public implementation. Point2Quad~\cite{point2quad} releases its network code. We found no public pretrained weights for its test procedure, and the repository's \href{https://github.com/cognaclee/Point2Quad/issues/1}{request for the trained model} remained open when checked. Its preprocessing and postprocessing tools are distributed only as Windows executables. We ran neither method and obtained no comparable reconstruction scores for Table~\ref{tab:tntall}.

\paragraph{Parametric-method availability and execution.}
At evaluation time, no runnable public official implementations were available for ParseMVS~\cite{parsemvs} or LAST~\cite{last}. GeoTopoBRep~\cite{geotopobrep} provided only a release-announcement README. Among related CAD B-rep generators, we also found no runnable official release of SolidGen~\cite{solidgen}. These methods were not included in quantitative comparison. We executed the released DRPG and BrepGaussian pipelines on all 22 cases. DRPG terminated with SIGSEGV during rasterization-context initialization before optimization. BrepGaussian produced no final geometry: 20 cases reported CUDA illegal memory access during stage-one training, Meetingroom exited by a process kill, and Courthouse was terminated by the shared emergency memory guard.

\subsection{Mesh-based parametric baselines}
\begin{table}[H]\centering\footnotesize\setlength{\tabcolsep}{3pt}
\input{tables/spsr_postprocessing.tex}
\caption{\textbf{MVS $\to$ mesh $\to$ parametric surface.}}\label{tab:spsrpost}
\end{table}

\begin{table}[H]\centering\small\setlength{\tabcolsep}{6pt}\renewcommand{\arraystretch}{1.05}
\input{tables/spsr_quad_tnt.tex}
\caption{\textbf{SPSR-based TNT7 results.} F-score (\%), higher is better.}\label{tab:spsrquadtnt}
\end{table}

\begin{table}[H]\centering\small\setlength{\tabcolsep}{6pt}\renewcommand{\arraystretch}{1.05}
\input{tables/spsr_quad_dtu.tex}
\caption{\textbf{SPSR-based DTU15 results.} Mean bidirectional CD (mm), lower is better.}\label{tab:spsrquaddtu}
\end{table}

\subsection{DTU per-scan reconstruction results}\label{app:dtuconfig}
The DTU lattice spacing is determined from input observation statistics:
\[
 H=\min\!\left(2,\frac{18}{q\sqrt{m_{18}}}\right)\mathrm{mm},
\]
where $q$ and $m_{18}$ are defined as in Appendix~\ref{app:implementation}.1; $H=2$\,mm when $q=0$. The resulting spacings across the fifteen scans range from 0.106 to 0.325\,mm. The safety-recovery step is 0.125\,mm, and the minimum observation count at actual corners is $N_c=1$. All outputs pass complete continuous certification and are evaluated with the standard DTU evaluator.

\begin{table}[H]\centering\begingroup\fontsize{7.2}{8.4}\selectfont\setlength{\tabcolsep}{1.8pt}\renewcommand{\arraystretch}{1.03}
\resizebox{\textwidth}{!}{\input{tables/benchmark_dtu.tex}}\endgroup
\caption{\textbf{Complete DTU15 reconstruction results.} Per-scan mean bidirectional distance (mm) and scene mean, corresponding to main-text Table~\ref{tab:dtuall}. The depth-map reference and the point-cloud/image benchmarks are separated by intermediate representation. \rankLegend\ denote the top three surface distances within each benchmark; references are unranked. VoxelAtlas reports certified output.}\label{tab:dtuscans}\end{table}

\begin{figure}[H]\centering
\includegraphics[width=\textwidth]{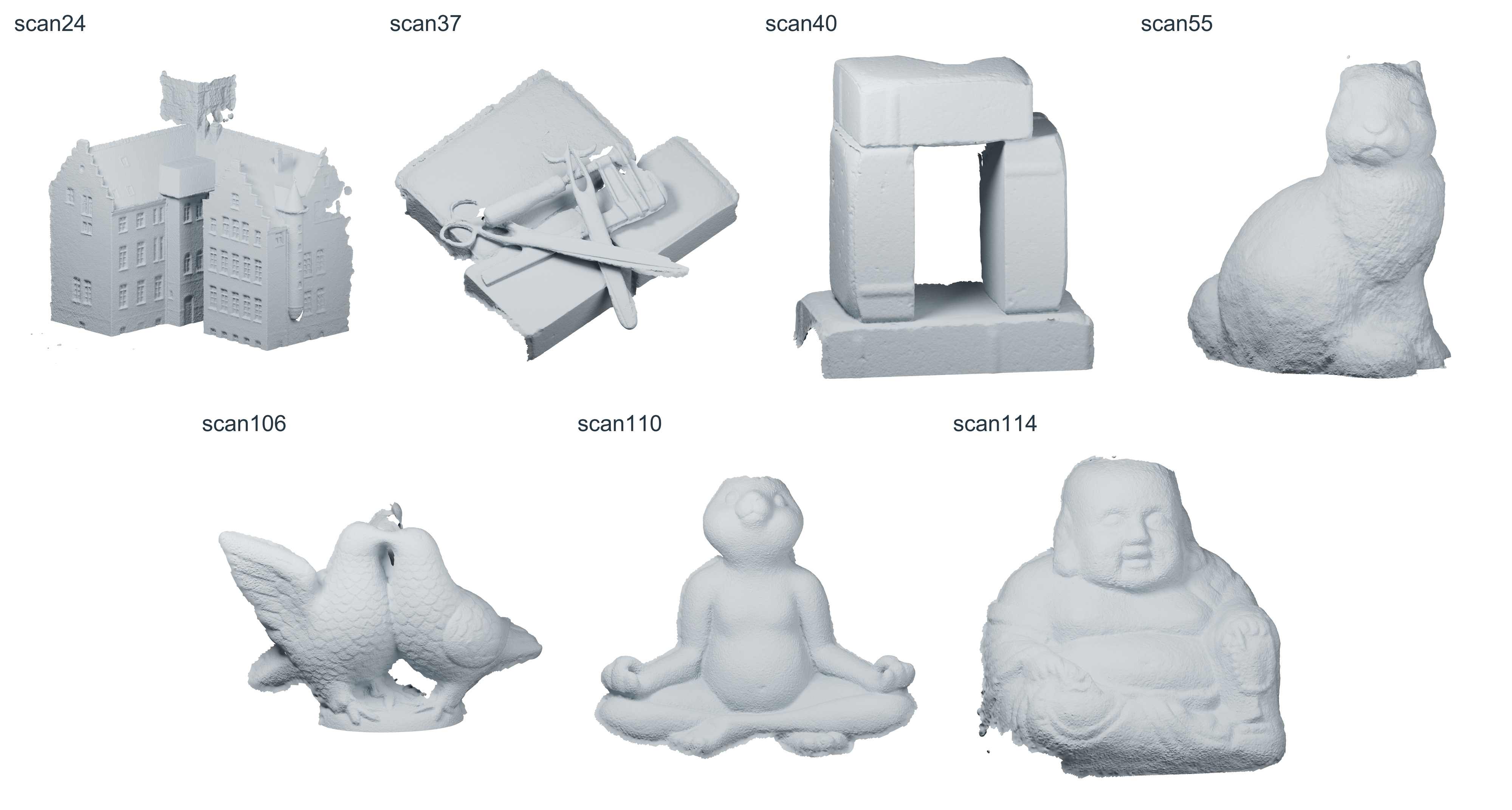}
\caption{\textbf{Visualization of VoxelAtlas results on DTU.}}\label{fig:dtu-visualization}
\end{figure}

\subsection{Reconstruction across MVS acquisition sources}\label{app:mvssources}
We run the direct shared-control constructor and complete certification on sixteen MVS sources, each with Barn, Caterpillar, Ignatius, Meetingroom, and Truck. Every one of the eighty surfaces passes full certification. Each pair of point and surface scores uses the same supplied scene alignment, crop, reference support, and distance tolerance. The constructor receives the supplied fused positions directly.

\begin{table}[H]\centering\footnotesize\setlength{\tabcolsep}{5pt}
\input{tables/mvs_sources.tex}
\caption{\textbf{Sixteen-source TNT reconstruction.} Each cell reports input-point F-score / certified-surface F-score (\%). Means average the same five scenes using unrounded scores.}\label{tab:mvssources}\end{table}

The table demonstrates the broad applicability of the construction.

\section{Real-Observation Measurements and Construction Controls}\label{app:controls}
\input{sections/observation_errors.tex}
\subsection{Connectivity evidence under common candidate carriers and geometry operators}
The matched comparison uses one scene input, carrier universe, assembly, certification, and evaluation protocol across cells. Rows vary proposal evidence and columns vary geometry readout. TSDF-sign, SPSR-sign, and NKSR-sign provide scalar-field crossings, and UNDC-edge supplies predicted crossings. Table~\ref{tab:pathsdetails} reports the five scenes for each proposal source and geometry operator.

\begin{table}[H]\centering\scriptsize\setlength{\tabcolsep}{4pt}
\sbox{0}{\input{tables/connectivity_details.tex}}\ifdim\wd0>\linewidth\resizebox{\linewidth}{!}{\usebox{0}}\else\usebox{0}\fi
\caption{\textbf{Per-scene layout and geometry results.} C is centroid/bilinear, K is KDE/bilinear, and J is joint fitting. The rightmost column gives direct geometric readout.}\label{tab:pathsdetails}
\end{table}

The common carrier universe is the union of occupied cells and admissible nonrecursive completion cells, computed once for each input. Each grid-edge ring in this universe is a possible face, identified by its cyclic carrier IDs. For a sign source, evaluate its field at the two grid-edge endpoints; propose the dual ring when endpoint signs differ, assigning an exact zero to the positive side. For UNDC-edge, use its predicted crossing probability at the same edge and threshold at $0.5$. Retain a proposal only when all its carriers belong to the common universe. All proposals use the same coverage-first assembly with edge-incidence and orientation checks; point-supported rings use count/covariance evidence instead of a field crossing. This changes proposal membership while holding assembly and the selected geometry operator fixed.

For the controlled sign adapters, TSDF averages $\operatorname{clip}((x-p)^\top n_p,-2H,2H)$ over observations within $2H$ of query $x$, with Gaussian distance weight of scale $H$; an unsupported query has value $2H$. Normals come from 32-neighbor PCA and are oriented by a minimum-spanning forest of the symmetric 16-neighbor point graph, with edge weights $1-|n_i^\top n_j|$. Components are traversed from the first unvisited representative in the fixed order. The root normal is signed so that its largest-magnitude coordinate is positive, and signs propagate by nonnegative neighboring dot products. Let $d$ denote the median eighth-neighbor observation spacing used for native voxel-$d$ representatives. SPSR uses screening weight 4 and native leaf width $2d$; its isovalue is the mean native field response at all retained input points. NKSR uses the released normal-conditioned model at voxel width $2d$, with $128d$ cores and $16d$ halos, and tests its native field at level zero. SPSR and NKSR are queried at the common grid-edge endpoints through their native field interfaces; unsupported NKSR endpoints do not propose a crossing. UNDC-edge uses its native noisy-point Boolean branch in common-$H$ coordinates, with 64-cell cores, 5-cell halos, threshold $0.5$, and no hole closing.

Ball-union queries $\min_{p\in X_d}\|x-p\|-H/2$, using radius $H/2$ and no normals. Here $X_d$ contains the original observations selected as native voxel-$d$ representatives; these are the same positions used by the oriented-point adapters. Voxel-occupancy boundaries use this same point set and grid scale, with node-centered half-open voxels and an occupied/empty endpoint transition. At least one observation defines occupancy, with no dilation or hole filling.

\paragraph{Geometry operators.}
C uses raw observation centroids for real carriers and completion positions for virtual carriers, followed by the degree-elevated bilinear net in Eq.~\eqref{eq:bilinearinit}. K estimates a weighted one-dimensional Gaussian KDE in each valid normal cylinder. For axial coordinate $t_j$, radial distance $\rho_j$, smallest covariance eigenvalue $\sigma^2$, and $b_0=4.5$\,mm, use $|t_j|\le3H$, $\rho_j\le H/2$ and weights $w_j=\exp[-\rho_j^2/(2(H/6)^2)-t_j^2/(2\min(4b_0^2,b_0^2+\sigma^2))]$. The bandwidth is $b=\operatorname{clip}_{[b_0/3,b_0]}((4/3)^{1/5}\sigma N_c^{-1/5})$. Histogram peaks initialize mean shift with damping $1/2$, at most 40 steps, and stopping displacement $H/1000$. Choose the highest-density mode, breaking ties by smaller $|t|$ and then smaller $t$. Move the centroid by $1.5t$ along its normal and retain the centroid if no mode is valid. K then initializes the same bilinear net as C.

J varies every shared corner and edge control and each patch center from K. It uses $\{1/4,1/2,3/4\}^2$ per patch and $\{1/4,1/2,3/4\}$ per unique edge. Correspondences are fixed to the nearest raw-observation 2\,mm voxel centroid at initialization. The objective sums squared sample residuals and adds $0.5$ times the summed parameter-domain integral of squared displacement. Jacobi-preconditioned conjugate gradients solve each coordinate from zero displacement with recomputed relative residual tolerance $10^{-5}$ and at most 40 iterations. 

\subsection{Component ablations and continuous-safety measurements}\label{app:component_ablation}
For each single-component control, use the MVSFormer++ observations of the corresponding Table~\ref{tab:tntall} VoxelAtlas run on Barn, Caterpillar, Ignatius, Meetingroom, and Truck. Except for the intervention named in each row, fix the input-derived frame, lattice spacing and phase, support tests, dynamic coverage ranking, five-control geometry construction of Appendix~\ref{app:gram}, certification settings, and scoring protocol. Full denotes the corresponding five-scene Table~\ref{tab:tntall} results. F-scores are averaged equally over scenes, and structural counts are summed.

The accuracy control retains complete certification. Cell-centroid placement fixes the original selected domain and fan identities, replaces actual-cell positions with their raw centroids, and recomputes virtual nodes and controls.

The combinatorial ablation removes the incidence cap, orientation parity, fan separation, and the vertex-fan closure in Appendix~\ref{app:certaccounting}. The original dynamic traversal continues to exhaustion and naturally accepts the complete supported candidate pool. A geometry constructor operating directly on carrier identities supports this unrestricted domain, after which the remaining continuous tests and recovery operate normally. The other two module ablations start from the original $Q_0$: one disables interpatch exclusion in core, parent, and window checks; the other disables the standalone whole-patch filter in core selection and window recovery. Edge- and vertex-contact predicates retain their own geometric conditions. Core keeps the certified original faces before window recovery.

$V$ counts vertices with disconnected or branched links, counting endpoints of nonmanifold edges once. $E$ counts edges with more than two incident faces. $O$ counts inconsistent components in the signed orientation graph of exactly two-face edges. For each scene, $I=1$ records a certified common interior point of two patches; $I=0$ records a complete permitted-contact proof for all potential pairs. To establish a positive witness, fix one of the four patch parameters and apply an outward-rounded Krawczyk inclusion test~\cite{rump2010} to the resulting three-variable equality system. Strict inclusion inside both patch interiors certifies a root, excluding prescribed shared-boundary contacts. A positive witness settles existence, so its search can terminate before counting all intersections.

$U_\ell$ counts retained patch domains without a completed regularity and injectivity certificate over their entire retained parameter domains. For restricted patches, certification applies to the retained parameter window. Counts are computed on each variant's output. Full and Core have complete whole-domain and pair certificates.

\begin{table}[H]\centering\begingroup\fontsize{8.5}{10.2}\selectfont\setlength{\tabcolsep}{4pt}
\input{tables/structural.tex}\endgroup
\caption{\textbf{Per-scene component ablations.} $F$ is a percentage; $V/E/O/U_\ell$ are counts. $I$ is the certified interpatch-intersection existence indicator. Row definitions match Table~\ref{tab:components}; the local proof budget is unchanged. Structural counts refer to the retained output of each variant.}\label{tab:structural}\end{table}

\paragraph{Lattice-spacing sensitivity.}
We evaluate three lattice spacings, $0.8H_0$, $H_0$, and $1.2H_0$, using the same MVS observations and unchanged reconstruction and certification pipeline on Barn, Caterpillar, Ignatius, Meetingroom, and Truck. Here $H_0$ is the default input-derived spacing for each scene. Table~\ref{tab:gridspacing} reports the final F-score and certified patch count. The five-scene mean F-score changes by less than 0.6 percentage points across the three settings, while the total number of certified patches varies approximately with the inverse square of lattice spacing.

\begin{table}[H]\centering\footnotesize\setlength{\tabcolsep}{7pt}
\begin{tabular}{lrrr}
\toprule
Scene & $0.8H_0$ F / patches & $H_0$ F / patches & $1.2H_0$ F / patches \\
\midrule
Barn & 59.27 / 17,464,153 & 59.90 / 11,139,469 & 60.22 / 7,594,164 \\
Caterpillar & 51.59 / 3,615,060 & 51.80 / 2,236,367 & 51.69 / 1,506,875 \\
Ignatius & 83.54 / 303,253 & 82.14 / 180,672 & 80.41 / 118,637 \\
Meetingroom & 36.58 / 6,051,962 & 36.50 / 3,921,804 & 36.24 / 2,730,845 \\
Truck & 69.91 / 1,999,903 & 69.82 / 1,248,773 & 69.38 / 834,094 \\
\midrule
Five-scene mean F / total patches & 60.18 / 29,434,331 & 60.03 / 18,727,085 & 59.59 / 12,784,615 \\
\bottomrule
\end{tabular}
\caption{\textbf{Lattice-spacing sensitivity.} Each entry gives final F-score (\%) and certified patch count. $H_0$ denotes the default input-derived spacing for each scene. The bottom row reports the equally weighted five-scene mean F-score and total patch count.}\label{tab:gridspacing}
\end{table}

\subsection{Surface representation comparison}\label{app:representations}
Table~\ref{tab:basisscenes} gives the scene scores for Section~\ref{sec:representations}. The B\'ezier row gives the corresponding Full results from Table~\ref{tab:tntall}. All alternatives start from the same scene-specific proposal domain and original MVS observations. The fitted parametric variants follow the TNT scoring procedure in Appendix~\ref{app:evaluation}.

The quadratic B-spline uses a single clamped span with knot vector $(0,0,0,1,1,1)$ in each parameter direction. The biquadratic Hermite fit has four corner positions $P_{ij}$, four edge vectors $E_e$, and one interior vector $D=\tfrac14 S_{uv}(0,0)$: nine three-dimensional vectors, or 27 scalar degrees of freedom. An edge's middle Bernstein control is
\begin{equation}
 C_e=\tfrac12(P_{e,0}+P_{e,1})+E_e.
\end{equation}
With $C_{00}=P_{00}$, $C_{20}=P_{10}$, $C_{02}=P_{01}$, and $C_{22}=P_{11}$, the remaining control follows from
\begin{equation}\begin{aligned}
 S_{uv}(0,0)&=4(C_{11}-C_{10}-C_{01}+C_{00}),\\
 C_{11}&=D+C_{10}+C_{01}-C_{00}.
\end{aligned}\end{equation}
The edge vector $E_e$ is shared according to the global edge identity. These coordinates span the same biquadratic space. Each fit varies all nine local vector coefficients. Vertices and edge variables are shared globally, and each patch has its own interior variable. The two systems are assembled separately in their respective bases from the same nearest MVS observations, using the unfitted surface to establish three target sites per edge and nine per patch. Both minimize the unregularized squared three-dimensional residual using preconditioned conjugate gradients with a relative tolerance of $10^{-5}$ and a limit of 200 iterations. For continuous certification, the fitted maps are represented exactly in the biquadratic Bernstein basis.

\begin{table}[H]\centering\footnotesize\setlength{\tabcolsep}{5pt}
\input{tables/basis_scenes.tex}
\caption{\textbf{Per-scene surface representation results.} Final surface F-score (\%) for the five MVSFormer++ scenes. B\'ezier reports the main benchmark values. The remaining rows are the measured representation variants.}\label{tab:basisscenes}
\end{table}

\subsection{Real-observation geometry readout}\label{app:realgeometry}
This diagnostic uses the complete real MVS point sets of Ignatius, Truck, Caterpillar, Barn, and Meetingroom. Each perturbation is applied to the complete input before reconstruction. Measurements use fixed input-derived frames: 48\,mm square parent charts, 8\,mm tiles, and a $\pm50$\,mm normal readout band. Surface heights use the original $4\times4$ area integration within each tile.

\paragraph{Selection and confirmation.}
Each scene uses a fixed local evaluation region shared by all three perturbation conditions. Response errors use locations supported by both the target and reconstructed output; coverage loss is reported separately.

\paragraph{Perturbations and readout.}
$W$ adds independent Gaussian displacement along world $x,y,z$, with standard deviation $\sqrt3$\,mm per axis and vector RMS approximately 3\,mm. Both $Z$ conditions apply a scalar field along the frozen parent-chart normal, which also defines the response direction. The sinusoidal field is $5\sin(2\pi x/(1\,\mathrm{m})+\phi)$ in millimeters, where $x$ is the world $x$ coordinate. The other condition uses a Mat\'ern-type field with $\nu=3/2$, a 50\,mm half-correlation distance, a 25\,mm latent grid, and Laplace marginals of scale 2.5\,mm. The three conditions are applied separately. In scene order Ignatius, Truck, Caterpillar, Barn, Meetingroom, the sinusoidal phases are $\pi/2,\pi/4,\pi/4,\pi/8,\pi/16$.

Let $a_t$ and $b_t$ denote the baseline and perturbed reconstructed mean normal heights on a common tile $t$. For $W$, report the RMS response $b_t-a_t$ and its ratio to the injected point displacement projected onto the frozen normal. For $Z$, explicitly transport the baseline surface by the known field, giving target height $h_t$. Report the RMS of $b_t-h_t$ and the least-squares gain of $b_t-a_t$ against $h_t-a_t$. Tile means have equal weight within the pooled statistics. Intervals use 500 bootstrap resamples of parent regions, retaining the original tile weights. The confirmation criteria are a $W$-gain upper interval bound below 1; a $Z$-gain interval within $[0.9,1.1]$ and transport-error upper bound at most 1\,mm; and coverage loss at most 2 percentage points per condition.

\begin{table}[H]\centering\footnotesize\setlength{\tabcolsep}{4pt}
\input{tables/real_geometry_W.tex}
\caption{\textbf{Local scatter response on real MVS inputs.} RMS values are in millimetres. Coverage loss is the percentage-point loss of baseline-supported cells over the fixed evaluation region; newly supported cells do not offset lost cells.}\label{tab:realgeometryW}
\end{table}

\begin{table}[H]\centering\footnotesize\setlength{\tabcolsep}{5pt}
\input{tables/real_geometry_Z.tex}
\caption{\textbf{Coherent normal-displacement transport on the same frozen local sets.} Transport RMS and its 95\% upper bound are in millimetres.}\label{tab:realgeometryZ}
\end{table}

\section{Shared Patch Maps and Queries}\label{app:output}
Shared endpoint and middle controls give identical boundary curves under parameter reversal, defining a globally continuous map on $|Q|$.
The patch-local first derivative is
\begin{equation}S_{q,u}=2\sum_{a=0}^1\sum_{b=0}^2 B_a^1(u)B_b^2(v)(C_{q,a+1,b}-C_{q,a,b}).\end{equation}
The analogous $v$ derivative supports patch-local tangent queries. Position evaluation and resolution-flexible tessellation use the same stored map. Coefficient changes to polynomial or single-span clamped quadratic B-spline bases preserve that map. Exact basis conversion preserves the parametric domain's adjacency and boundary identifiers. Parameter restriction assigns boundary identities as described in Appendix~\ref{app:safety}.

\subsection{Local uses and numerical checks}\label{app:nativeops}

All operations use the Courthouse region described in Section~\ref{sec:nativeops}. Single-patch tasks act on one native patch within this region; multi-patch tasks preserve its actual shared identities. The region has 84 internal shared edges and 28 outer-boundary edges. Cross-patch patterns maintain field agreement at 31 checked positions on each shared edge. Both edited copies are checked at $17\times17$ positions per patch, totaling 14,161 positions per copy: no nonfinite values, nonpositive area elements, or orientation reversals relative to the original model are detected. Shared-control differences and outer-boundary displacements are zero.

\paragraph{Geometry-preserving operations and paths.}
We directly construct a parameter-domain diagonal as a quartic CAD curve, and perform parameter-window restriction, de Casteljau subdivision, degree elevation, and knot insertion. Subdivision produces four Q2 child patches; degree elevation converts Q2 to Q3; knot insertion increases the control-point count from nine to sixteen. Each operation preserves the original surface without refitting. Physical-scale path design includes an approximately 0.992\,mm-wide surface strip, a piecewise path constrained by chord error, and analytic-normal-following poses. The 23 path segments have maximum chord error 0.00591\,mm at 851 checked positions, below the prescribed 0.01417\,mm tolerance; 81 geometric poses are saved and read back.

\paragraph{CAD construction and geometric clearance.}
Letter-contour mapping produces 18 quartic CAD edges. A four-hole surface panel can be extruded along a fixed direction into one valid solid. A separate single-patch hole targets removal of 8\% of physical surface area, with approximately $0.00009\%$ relative error under an independent CAD area check. For a saved region-edit copy, subsequent CAD sectioning produces seven valid curve edges. Trimming retains the part inside a cylinder sized to target 15\% of the original area. The retained area has $0.14\%$ relative error, and the trimmed output contains ten valid CAD faces, each extrudable along a fixed direction into a separate solid. A local cover plate uses B\'ezier control bounds to provide 2\,mm geometric clearance. The CAD objects pass save/reopen and kernel-validity checks. Region-area trimming and editing are performed on independent copies of the original network.

\paragraph{Fields on the reconstructed surface.}
We assemble stiffness $K$ and mass $M$ in the native analytic metric with bilinear field basis functions, $2\times2$ Gauss integration per field cell, and shared edge nodes. In the local Cartesian coordinates $(x,y)$ in mm, let $g_{a,b,s}=\exp(-[(x-a)^2+(y-b)^2]/(2s^2))$. The 841-DoF scalar field solves the free rows of $Ku=b$ with zero outer-boundary values and load $b$ integrated against $10^{-4}g_{-25,10,30}$. The relative algebraic residual is $2.2\times10^{-14}$ and shared field nodes agree exactly. Starting from nodal values of $g_{-35,5,15}$, ten backward-Euler diffusion steps solve $(M+\Delta t K)u^{k+1}=Mu^k$ on all nodes, imposing natural no-flux conditions. The step size is $100$ and total time is $1000$ in solver units. The relative drift in $\mathbf 1^\top Mu$ is $6.1\times10^{-16}$ and the squared discrete $L_2$ norm $u^\top Mu$ decreases from 398.64 to 112.71. Local harmonic coordinates drive cross-patch patterns, with no parameter-orientation reversal at 3,136 checked positions. Six Neumann modes of $K\phi=\lambda M\phi$ are computed in the same metric and saved.

\paragraph{Direct second-order readout.}
We select one interior position per patch for 49 world-coordinate curvature queries. The native method locates its own parameter coordinates, and all queries are valid. After sorting the absolute values of the two principal curvatures, comparison with independent OCCT readout of the same frozen continuous model gives $0.00469\%$ overall relative $L_2$ error.

\paragraph{Geometric queries and attachment.}
Local scan planning selects one viewpoint covering all 441 checked positions. Placing eight sensors on 841 surface nodes reduces the node-graph-distance covering radius from 70.24 to 35.63\,mm. For an attached density after editing, updating by the area-element change preserves total quantity, whereas retaining the original density increases it by approximately 2.01\%. Nine nonnegative exposure weights $t_j$ control nine cached source positions, with normalized response $r_i=\sum_{j=1}^{9}A_{ij}t_j$; coefficients are proportional to visibility times the absolute incidence cosine divided by squared distance. Using normalized Jacobian-area weights $w_i$ and enforcing $\sum_i w_i r_i=1$, minimizing weighted RMS deviation from unit response, $\sqrt{\sum_i w_i(r_i-1)^2}$, reduces the error over 441 reachable positions from 0.00888 to 0.00585.

\section{Scale and Computational Resources}\label{app:scalability}
\begin{table}[H]\centering\footnotesize\setlength{\tabcolsep}{4pt}
\input{tables/scalability.tex}
\caption{\textbf{Matched TNT7 certified generation.} Monolithic and chunked execution use the same prepared MVSFormer++ observations, lattice settings, global selection, shared-control geometry, and complete certification. Observation counts refer to the prepared reconstruction inputs. Chunking uses 256-cell cores, eight-cell halos, and zero offset. Change is chunked/monolithic time minus one. Mean times weight scenes equally, and their percentage changes use ratios of unrounded mean times; the five-scene subset excludes Church and Courthouse. The seven-scene chunked mean is \OursTNTTime\ minutes. Timing starts with loading the prepared observations and ends at the fully certified network.}\label{tab:scalecomplete}\label{tab:scalability}\end{table}

The seven TNT scenes average \OursTNTSeconds\ seconds (\OursTNTTime\ minutes) of continuous chunked generation, compared with 554.67 seconds (\OursTNTMonolithicTime\ minutes) monolithically. The ratio of these means gives a 5.70\% chunking overhead. Excluding Church and Courthouse, the five-scene means are 412.89 seconds (6.88 minutes) with chunking and 403.56 seconds (6.73 minutes) monolithically, a 2.31\% overhead. All seven pairs pass complete certification, retain the same per-scene patch counts, and have chunking overheads of -3.35--\OursTNTMaxBlockOverhead\%.

The paired runs use 10 cores of an Intel Xeon Platinum 8470Q and an RTX 4080 SUPER. Across the seven scenes, peak RAM is \OursTNTMonolithicRAM\,GiB for monolithic execution and \OursTNTChunkedRAM\,GiB for chunked execution. Peak VRAM is \OursTNTGPUPeak\,GiB in both modes. MVSFormer++ observation acquisition averages 11.40 minutes and is reported separately from VoxelAtlas generation.

The geometry stage assembles local five-control systems and one shared coefficient per edge. A stored network has one control vector per vertex, unique edge, and face.

Within each MVS pair, the original observation multiplicities, frame, lattice scale and phase, proposal and selection rules, fan identities, and complete continuous-domain proofs are fixed. Source placement uses batches of up to 65,536 carriers in the five-control implementation. Local front-end blocks use one CPU intra-operation thread, with the original eight-thread pool restored before global selection.

\input{sections/certification.tex}

\section{Chunked Execution and Global Checks}\label{app:chunked}
The matched seven-scene MVS comparison in Table~\ref{tab:scalecomplete} uses normal-fiber placement and the five-control construction in Appendix~\ref{app:gram}. One global lattice uses 256-cell cores, eight-cell halos, and zero offset. Local blocks retain the 27-cell normal neighborhood and positioning support with normal extent $3H$ and tangential extent $H/2$.

The integer lower anchor of all ring cells, including a missing corner, determines candidate ownership. Pooling precedes global selection and fan splitting, preserving the complete proposal set. Real carriers are positioned once; virtual carriers combine selected completion votes. Global identities determine control sharing. Patch-orientation signs multiply native UV orientations in the checks, without changing controls or parameter coordinates.

\subsection{Additional large-environment visualizations}\label{app:largeviews}
\begin{figure}[p]\centering
\includegraphics[width=\textwidth,height=.82\textheight,keepaspectratio]{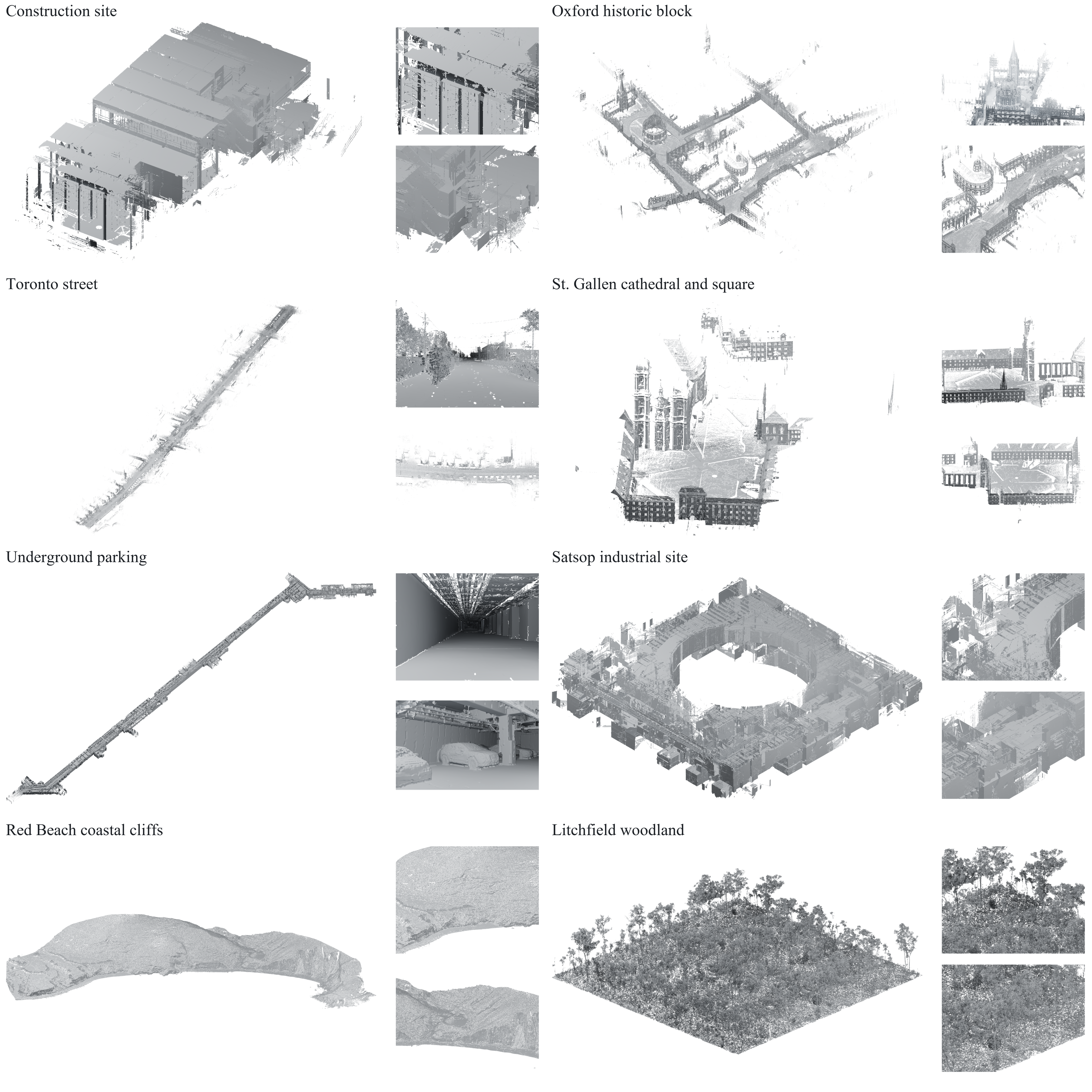}
\caption{\textbf{Eight large-environment visualizations.} Left to right, top to bottom: construction site, Oxford historic block, Toronto street, St. Gallen cathedral and square, underground parking, Satsop industrial site, Red Beach cliffs, and Litchfield woodland. Each scene is shown in a full overview and two parallel local views.}\label{fig:large-eight}
\end{figure}

Figure~\ref{fig:large-eight} shows eight environments with local views. Table~\ref{tab:largeinputs} identifies the released inputs, their physical extents, and measured reconstruction times; each panel uses its own camera. Litchfield combines the train, validation, and test spatial regions of one approximately $100\times100$\,m plot.

\begin{table}[H]\centering\footnotesize\setlength{\tabcolsep}{5pt}
\begin{tabular}{llrr}\toprule
Environment & Input source & Input extent (m) & Runtime (min)\\\midrule
Construction site & Hilti--Oxford 2022~\cite{hilti2023} & $37.79\times59.93\times16.26$ & 1.34\\
Oxford historic block & \href{https://ori-drs.github.io/datasets/oxford-spires/}{Oxford Spires}~\cite{oxfordspires} & $466.73\times436.84\times118.45$ & 57.31\\
Toronto street & \href{https://github.com/WeikaiTan/Toronto-3D}{Toronto-3D}~\cite{toronto3d} & $475.72\times1075.04\times54.57$ & 10.21\\
St. Gallen cathedral & \href{https://www.semantic3d.net/}{Semantic3D}~\cite{semantic3d} & $322.14\times474.54\times165.86$ & 2.31\\
Underground parking & \href{https://fusionportable.github.io/dataset/fusionportable_v2/}{FusionPortableV2}~\cite{fusionportablev2} & $529.53\times107.11\times8.48$ & 15.52\\
Satsop industrial site & DARPA SubT Urban Beta~\cite{subturban2021} & $100.53\times93.29\times27.80$ & 26.92\\
Red Beach cliffs & \href{https://zenodo.org/records/15095564}{Santorini Red Beach LiDAR}~\cite{bridgetsantorini} & $774.06\times487.75\times77.12$ & 8.99\\
Litchfield woodland & TLS forest benchmark~\cite{tlsforest2025} & $100.00\times100.00\times32.47$ & 14.25\\\bottomrule
\end{tabular}
\caption{\textbf{Inputs for the eight qualitative views.} Extents are the full reconstruction inputs' axis-aligned bounding-box dimensions in meters; runtimes are measured wall-clock times for the corresponding complete reconstruction runs. The local rendering views and crops have their own framing.}\label{tab:largeinputs}
\end{table}

\clearpage
\section{Additional Reconstruction Comparisons}\label{app:comparisons}
These larger views complement Figure~\ref{fig:comparison}. VoxelAtlas generally shows cleaner geometry and more distinct structural detail than the compared point-cloud-to-surface methods. Relative to GS-based methods, incomplete MVS observations leave holes in some regions. Orange boxes identify the corresponding local regions in VoxelAtlas.
\begin{figure}[H]\centering
\includegraphics[width=.86\textwidth]{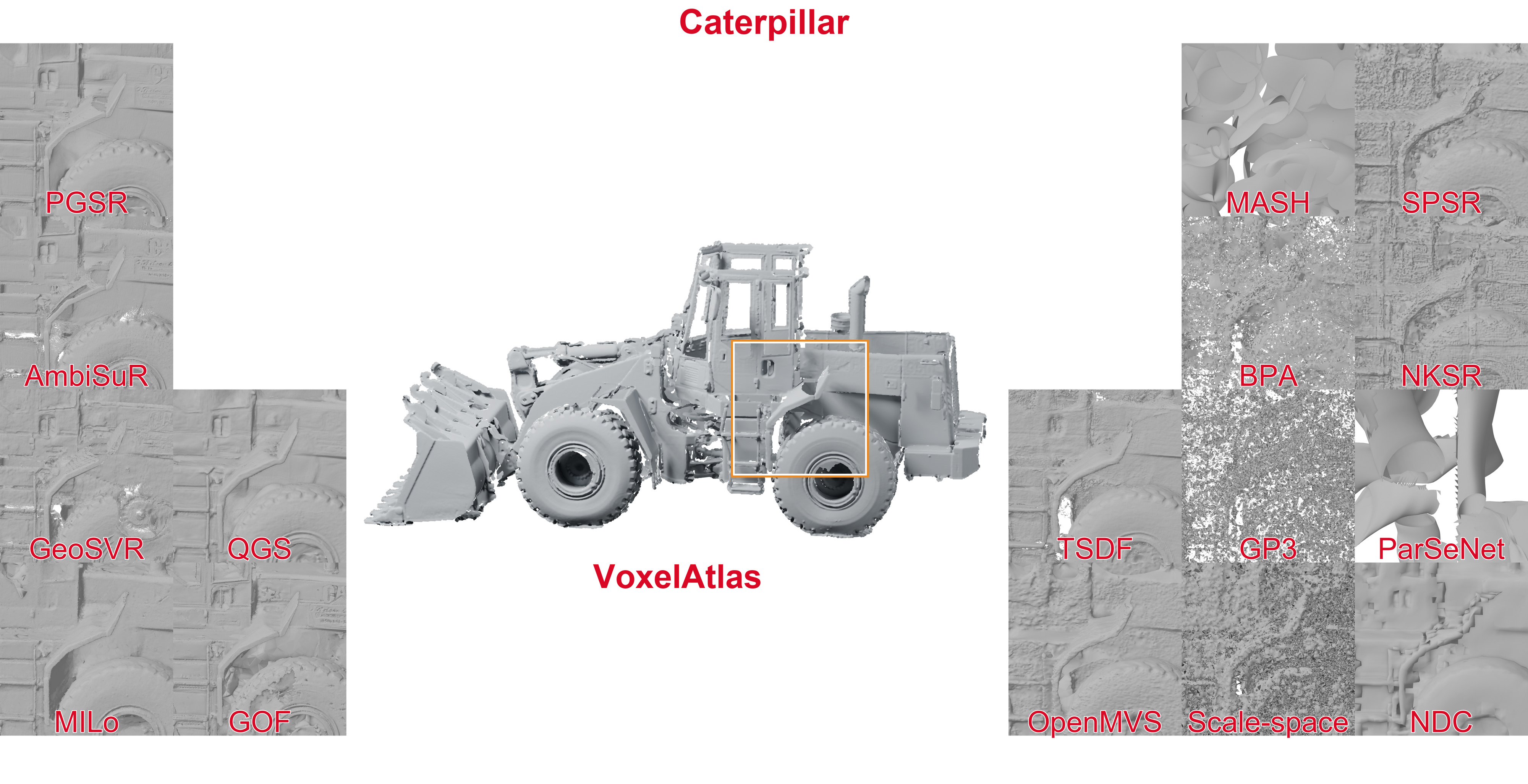}
\par\vspace{10pt}
\includegraphics[width=.86\textwidth]{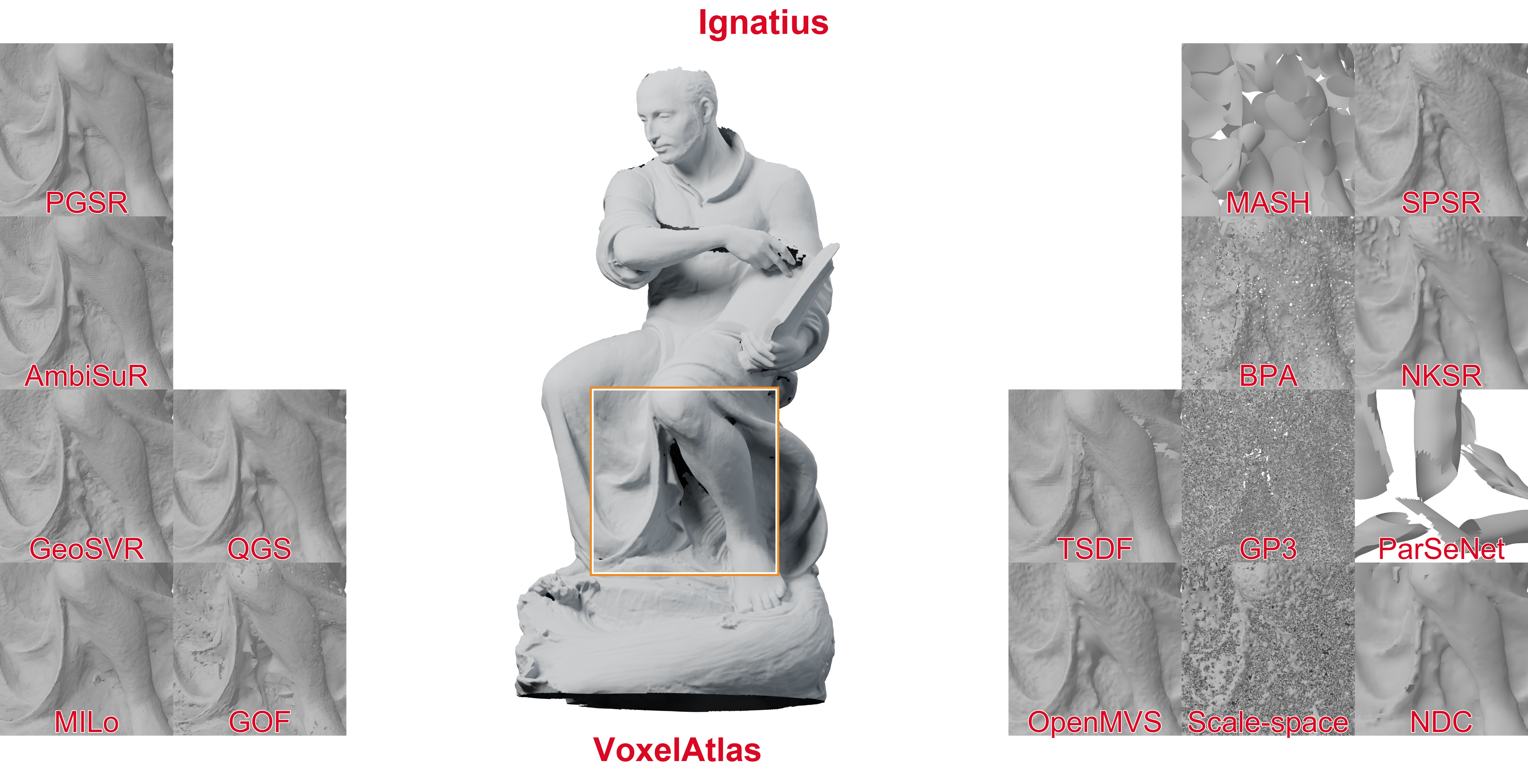}
\caption{\textbf{Additional reconstruction comparisons.} Caterpillar (top) and Ignatius (bottom).}\label{fig:comparison-gallery-1}
\end{figure}

\clearpage
\begin{figure}[H]\centering
\includegraphics[width=.86\textwidth]{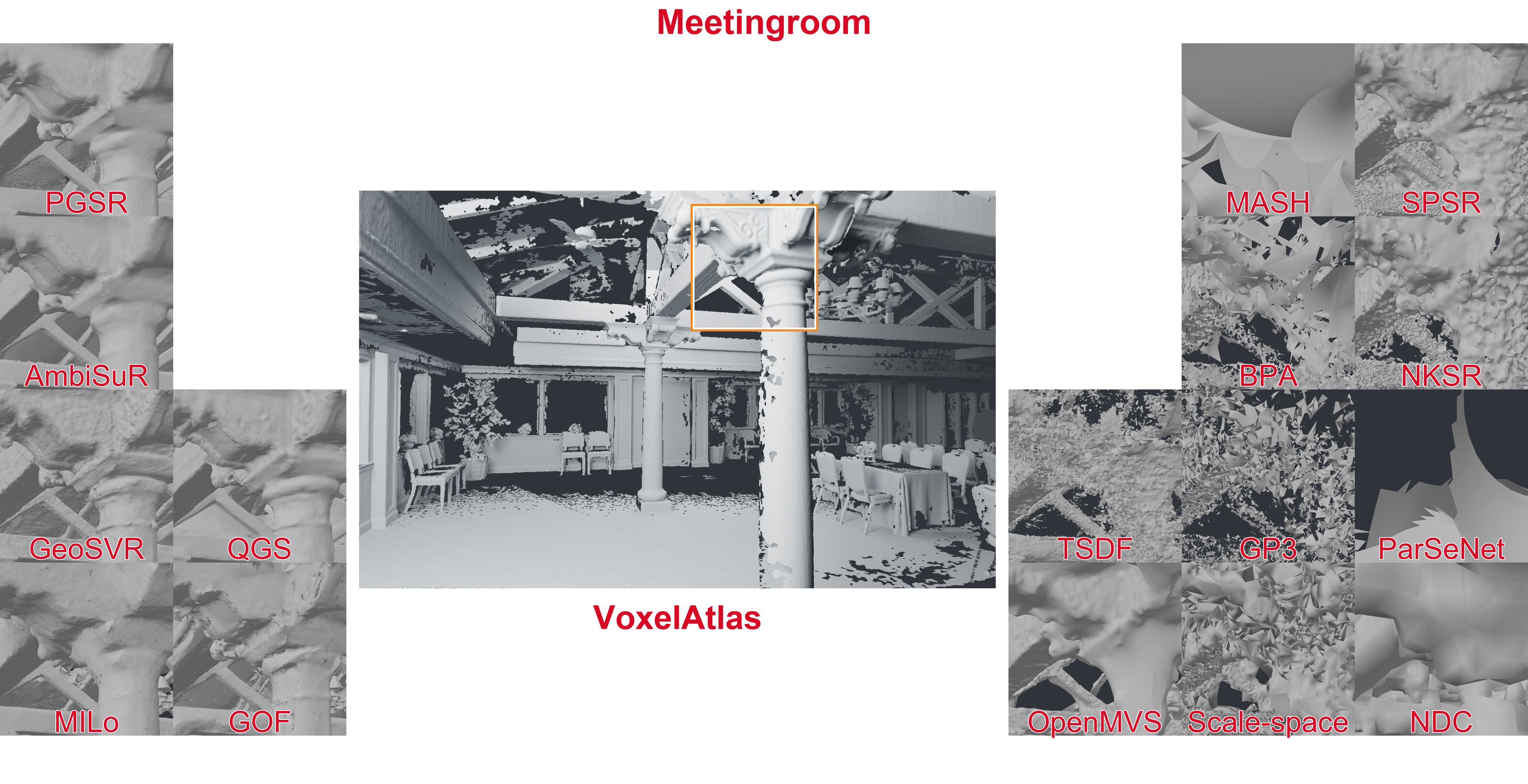}
\par\vspace{10pt}
\includegraphics[width=.86\textwidth]{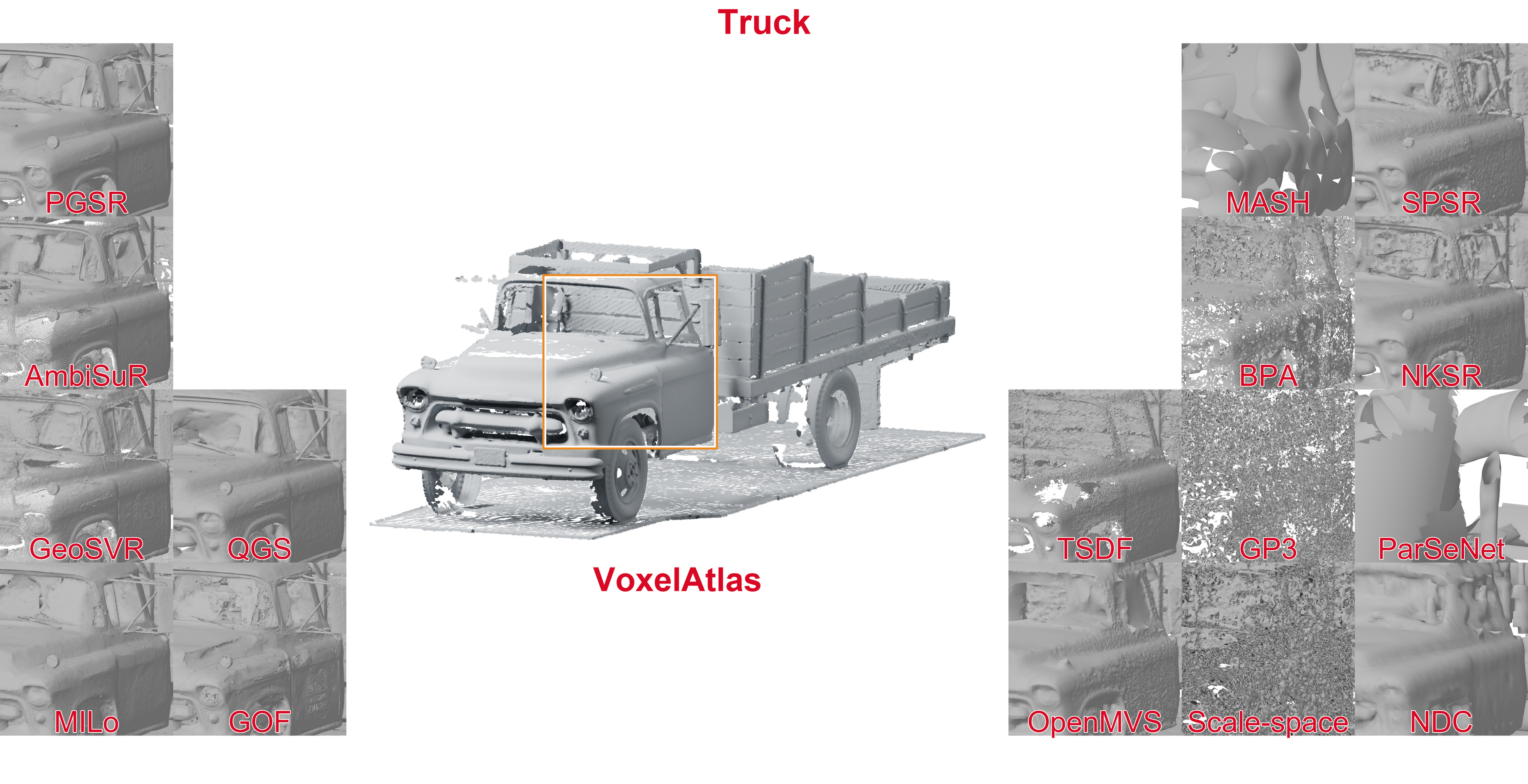}
\caption{\textbf{Additional reconstruction comparisons.} Meetingroom (top) and Truck (bottom).}\label{fig:comparison-gallery-2}
\end{figure}

\clearpage
\begin{figure}[H]\centering
\includegraphics[width=.86\textwidth]{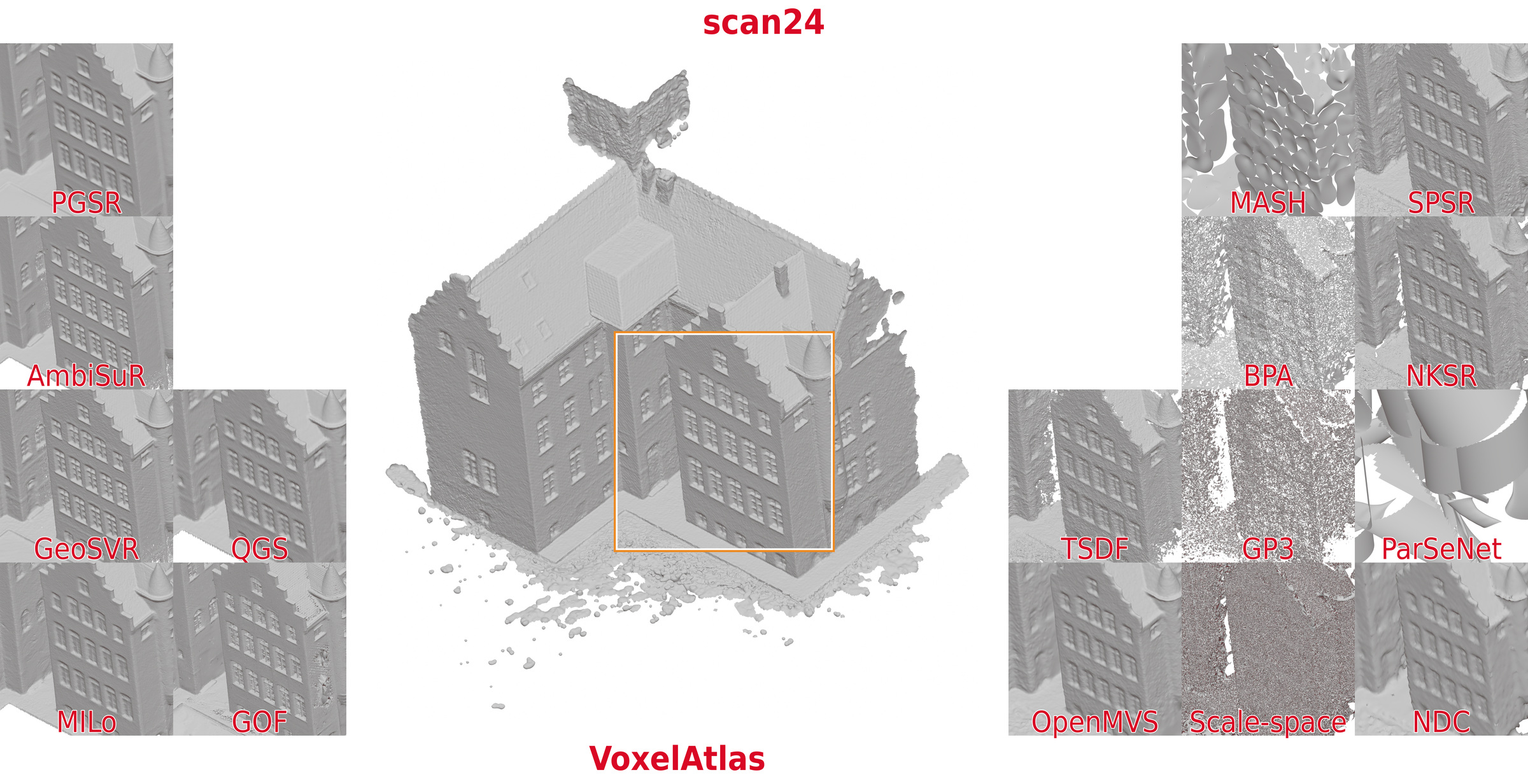}
\par\vspace{10pt}
\includegraphics[width=.86\textwidth]{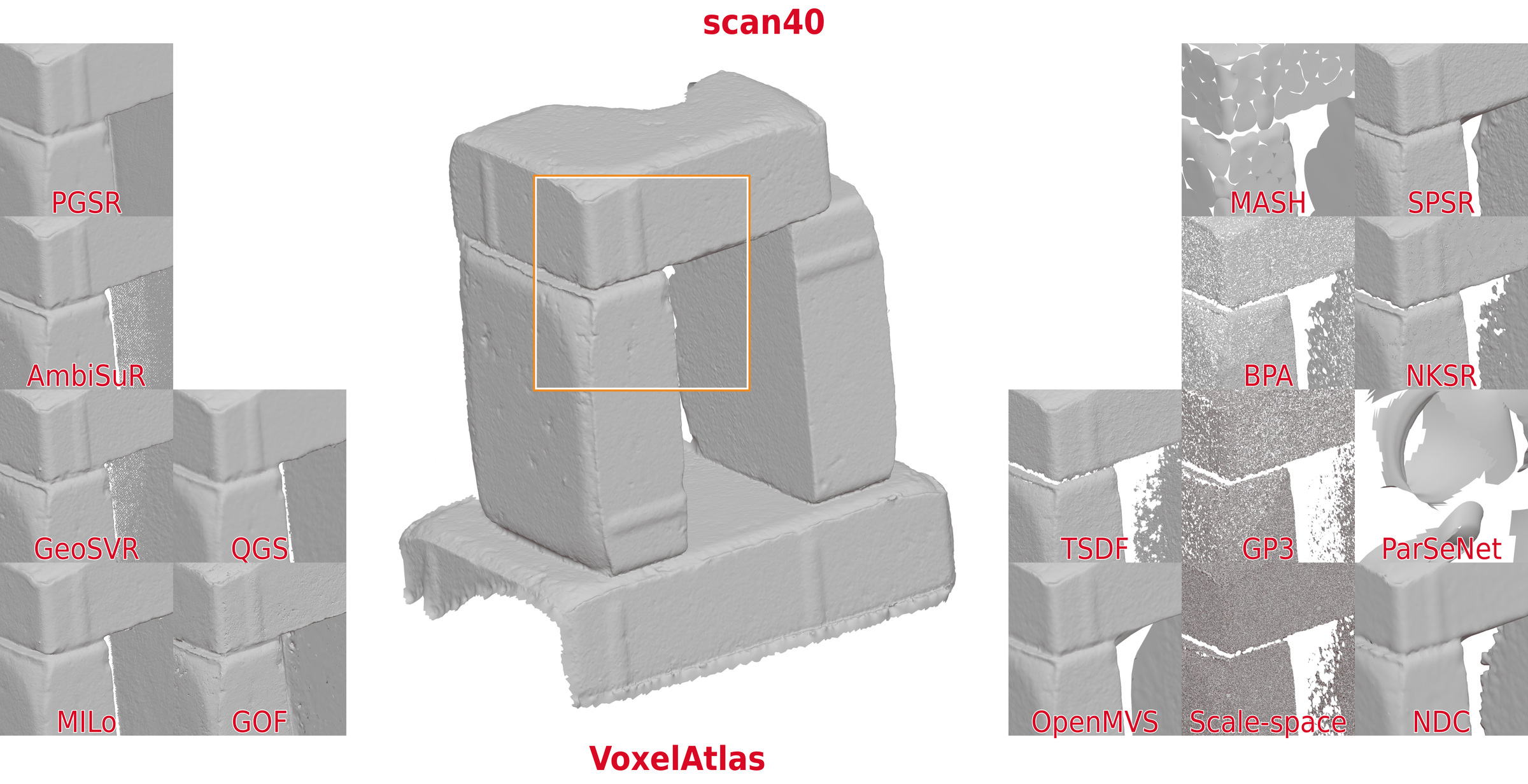}
\caption{\textbf{Additional reconstruction comparisons.} DTU scan24 (top) and scan40 (bottom).}\label{fig:comparison-gallery-3}
\end{figure}

\clearpage
\begin{figure}[H]\centering
\includegraphics[width=.86\textwidth]{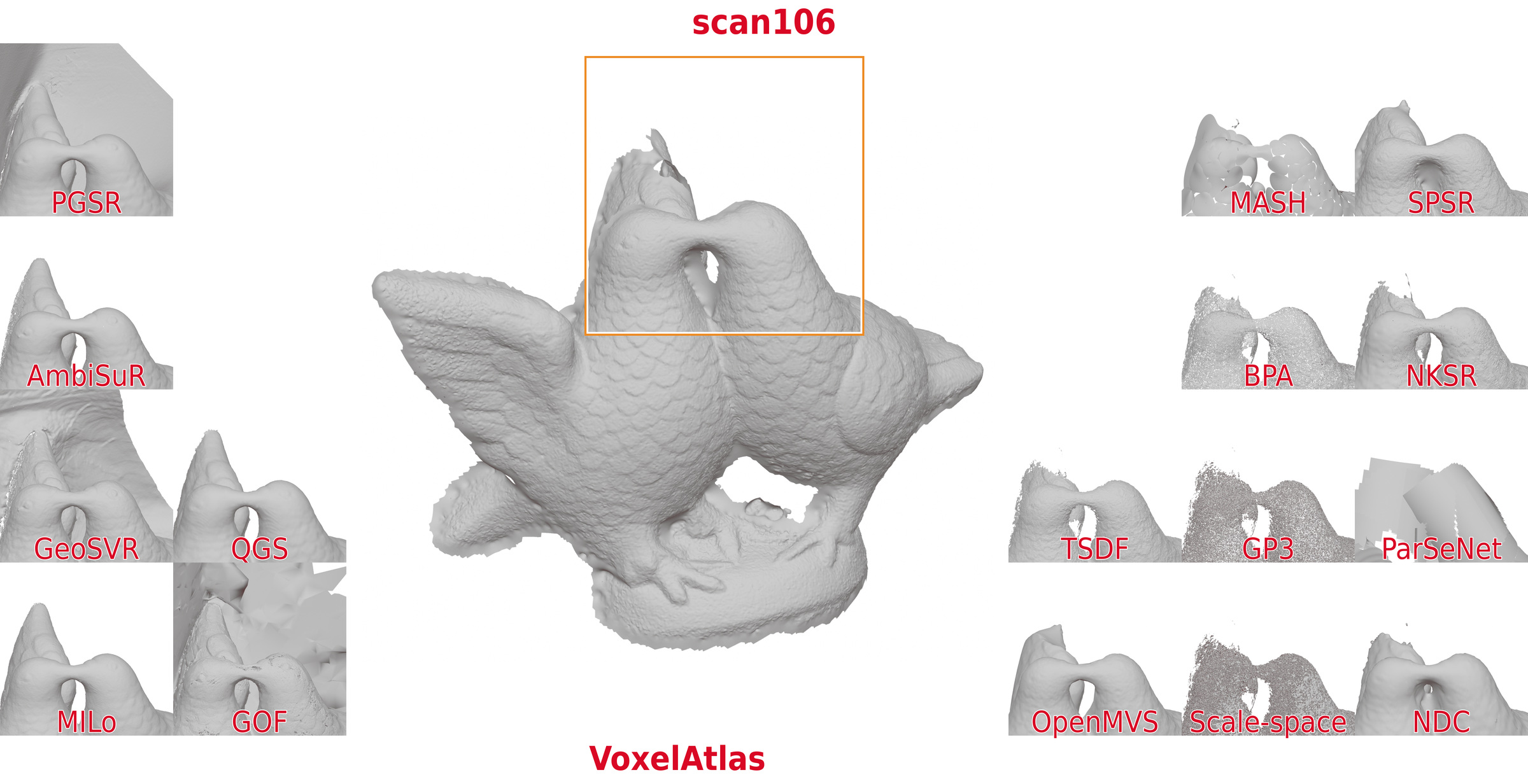}
\par\vspace{10pt}
\includegraphics[width=.86\textwidth]{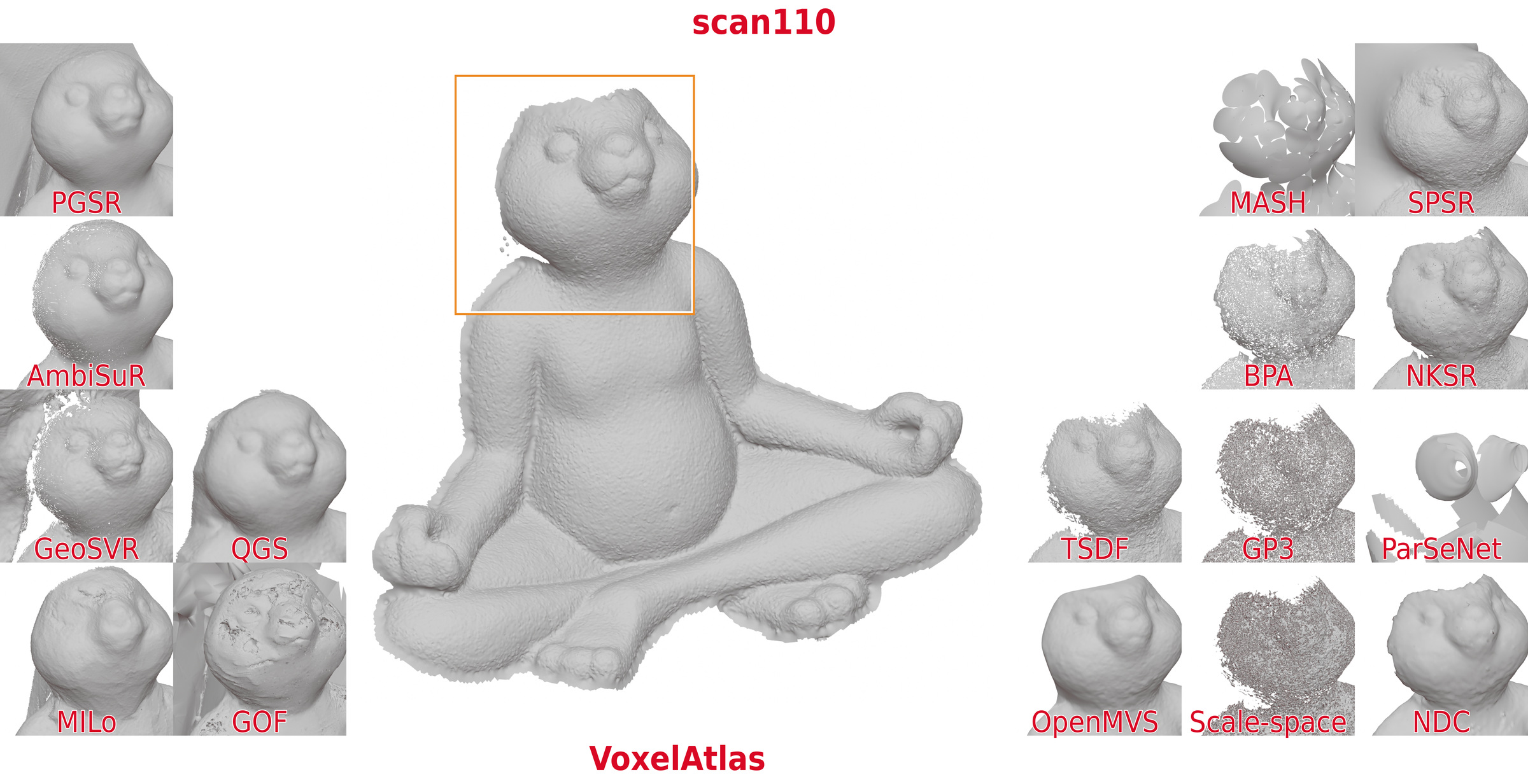}
\caption{\textbf{Additional reconstruction comparisons.} DTU scan106 (top) and scan110 (bottom).}\label{fig:comparison-gallery-4}
\end{figure}

\clearpage
\begin{figure}[H]\centering
\includegraphics[width=.86\textwidth]{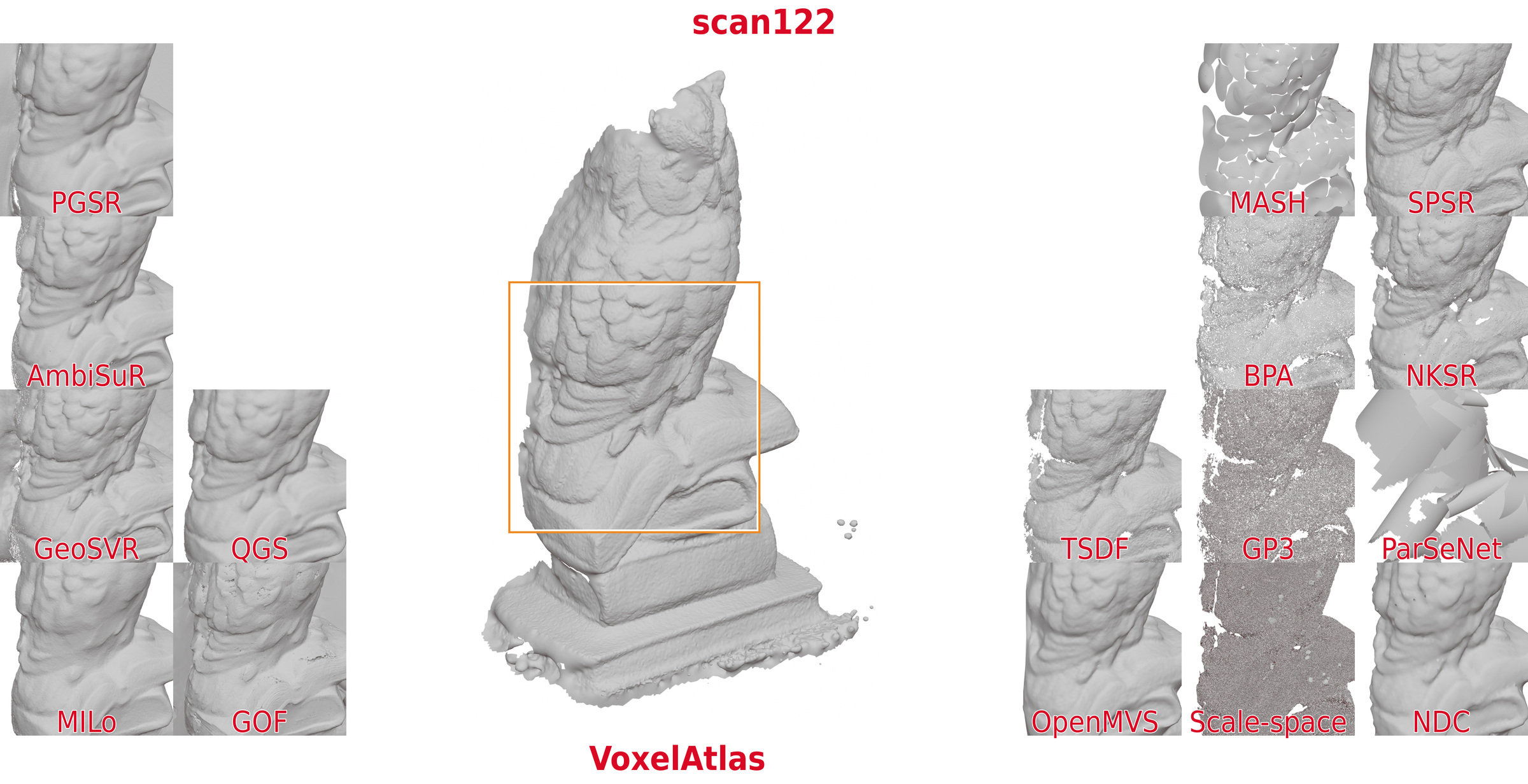}
\caption{\textbf{Additional reconstruction comparisons.} DTU scan122.}\label{fig:comparison-gallery-5}
\end{figure}

%% file: sections/implementation.tex
\section{Construction of the Combinatorial Surface Domain}\label{app:implementation}
The domain construction consumes the original fused observations $X$ in the reconstruction coordinate frame. Every count and moment is computed from these observations; coincident observations retain their multiplicity. The construction uses local geometric support and joint combinatorial constraints, followed by explicit shared-entity assignment.

\subsection{Lattice and observation statistics}
For a set of cells $U$, store counts $N_c$, first moments $s_c$, and second moments $T_c$ of $X$. Their pooled statistics are
\begin{equation}
 N_U=\sum_{c\in U}N_c,\qquad \mu_U=\frac{\sum_{c\in U}s_c}{N_U},\qquad
 \Sigma_U=\frac{\sum_{c\in U}T_c}{N_U}-\mu_U\mu_U^\top.
\end{equation}
Eigenvalues are ordered $\lambda_1\leq\lambda_2\leq\lambda_3$. The reconstruction uses fixed reference lengths and an input-dependent final spacing. In the TNT configuration, direction statistics are accumulated on a 36\,mm reference grid. Eligible direction cells have $N_c\geq5$, $\lambda_2/\max(\lambda_3,10^{-30})>0.05$, and $\lambda_1\leq0.35\lambda_2$. With $q$ the observation-mass fraction supported by this direction estimator and $m_{18}$ the median occupied-cell count at 18\,mm, the spacing is
\begin{equation}
 H=\operatorname{clip}_{[9,54]}\!\left(\frac{18}{q\sqrt{m_{18}}}\right)\mathrm{mm},\label{eq:scale-explicit}
\end{equation}
with the upper cap used when $q=0$. The DTU configuration is given in Appendix~\ref{app:dtuconfig}. The fixed reference lengths, dimensionless acceptance rules, and the computed spacing play distinct roles.

Let $n_c$ denote a supported local normal. An orthonormal frame is obtained from the normal second-moment initialization and the fourth-moment objective
\begin{equation}
 J(R)=\sum_cN_c\sum_{a=1}^3(n_c^\top r_a)^4,\qquad R=[r_1,r_2,r_3]\in SO(3).
\end{equation}
The fourth-moment objective is maximized by orthogonal Jacobi rotations. Initialization uses the canonical eigenframe of the normal second moment $\sum_c N_c n_c n_c^\top$, with the world frame used when this eigenbasis is unresolved. Each of at most 32 sweeps visits axis pairs $(1,2),(1,3),(2,3)$ in order. A pair with numerically flat angular variation is skipped, and a trial rotation replaces the current frame only on a strict increase of $J$. A sweep stops the iteration when its gain is at most $256\epsilon_{\rm mach}\max(1,|J|)$. A numerically isotropic fourth moment returns the world frame. The first two axes are signed by their largest-magnitude component, choosing the first coordinate in a tie, and the third is their normalized cross product. Let $o_0$ be the arithmetic mean of all original observation positions. For each observation $x_i$, let $c(i)$ denote its cell on the zero-origin, world-axis-aligned 36\,mm reference grid, with cell indices computed by componentwise floor division of $x_i$ by 36\,mm. Here $N_{c(i)}$ is the number of original observations in that cell, retaining coincident observations with their multiplicity. The grid phase uses the resulting reference-cell weights $w_i=1/N_{c(i)}$. With $y_i=R^\top(x_i-o_0)$, set
\begin{equation}
 z_a=\sum_iw_i e^{2\pi\mathrm i y_{ia}/H},\qquad o=o_0+R\frac{H}{2\pi}(\arg z_1,\arg z_2,\arg z_3)^\top.
\end{equation}
An unresolved circular sum, of magnitude at most $256\epsilon_{\rm mach}\sum_iw_i$, uses zero phase along that axis. Final indices are $\lfloor R^\top(x-o)/H\rfloor$. Integer cell and face identifiers remain global during block execution.

\subsection{Candidates and constrained face selection}\label{app:predicates}\label{app:selection}
The cells incident to a lattice edge define a cyclic ring. For an occupied cell $c$, let $B(c)=\{d:\|d-c\|_\infty\leq1\}$. For each face-adjacent real pair $c,d$, pool the observations in $B(c)\cap B(d)$, a $2\times3\times3$ block. The side is count-supported when the pooled count is at least one, and plane-certified when the count is at least four, $\lambda_2/\max(\lambda_3,10^{-20})\geq0.15$, and $\lambda_1/\max(\lambda_3,10^{-20})\leq0.35$. Four-real-cell enumeration requires all four sides to be count-supported and at least three to be plane-certified. Three-real-cell enumeration requires both real--real sides to be count-supported and at least one to be plane-certified.

For a ring $r$, let $U_r$ be its real cells and $P_r$ the following observation support predicate. A cell has a certified direction if its $B(c)$ has at least 12 observations, $\lambda_2/\max(\lambda_3,10^{-30})>0.05$, and $\lambda_1/\max(\lambda_2,10^{-30})\leq0.15$. If this test fails, use the same neighborhood around the parent index $\lfloor c/3\rfloor$ on the $3H$ grid with the thickness bound relaxed to $0.35$. Use the least-eigenvalue normal of the passing neighborhood. The density test is $\max_{c\in U_r}N_c\geq T$, where $T$ is derived from the occupied-cell log-count histogram using one to three Gaussian components selected by BIC. The threshold uses posterior $0.9$ for the highest-mean component and is zero when that component is unresolved. The pooled-plane test uses at least 20 observations in $U_r$, $\lambda_2/\max(\lambda_3,10^{-30})>0.05$, and $\lambda_1/\max(\lambda_2,10^{-30})\leq0.35$. Each real--real side also satisfies the latter thickness test with denominator floor $10^{-10}$ on its two cells alone. Then $P_r$ is true if either
\begin{enumerate}
\item the density or pooled-plane test passes and every real cell has at least five observations or a certified direction, or
\item every real cell has a certified direction and all absolute pairwise normal dot products are at least $1/\sqrt{2}$.
\end{enumerate}

Let $j_k$ be the four corner cross products of the bilinear chart of cyclic representative positions, and $a=\sum_k j_k$. The oriented chart test $C_r$ requires $\|a\|>\eta$ and $j_k^\top a/\|a\|>\eta$ for every $k$, with $\eta=256\epsilon_{\rm mach}\max(1,\max_k\|j_k\|)$. A four-real-cell ring uses the raw centroids. It is eligible after enumeration if $C_r$ holds, or if both of the following hold:
\begin{itemize}
\item $P_r$ holds or the pooled ring satisfies $\lambda_2/\max(\lambda_3,10^{-30})>0.05$ and $\lambda_1/\max(\lambda_2,10^{-30})\leq0.15$.
\item Every ring cell has at least five observations, or the four corner cross products have a common strict sign when projected onto the pooled least-eigenvalue normal.
\end{itemize}
For three real cells, project the missing cell center onto their pooled raw eigenplane. The projection must be in its original half-open cell. With this projected fourth point, the ring is eligible if $C_r$ holds or if $P_r$ holds together with $\lambda_2/\max(\lambda_3,10^{-30})>0.05$ and $\lambda_1\leq(4.5\,\mathrm{mm})^2+0.15\lambda_2$. This test uses only original observations and is nonrecursive.

After selection, only accepted completions vote for each virtual carrier. For a selected completion $r$, let $z$ be its missing-cell center, $n_r$ its pooled raw normal, and $\bar v_r=\sum_{c\in U_r}N_c v_c/\sum_{c\in U_r}N_c$ the count-weighted mean of the real corners after normal-fiber readout. Its vote is $z-n_r n_r^\top(z-\bar v_r)$ if this lies in the half-open missing cell, and the original raw-plane projection otherwise. Votes for the same carrier are accumulated in candidate order and averaged with equal weights before shared controls are built. Virtual carriers contribute no observation mass.

Selection uses a candidate's pooled observation eigenplane and projected centroid polygon. With ring-axis unit vector $e_r$, pooled normal $n_r$, and polygon area projected onto that axis $A_r^{\rm proj}$, define
\begin{equation}
 q_r=\left[1-\operatorname{clip}_{[0,0.75]}\!\left(\frac{\lambda_1}{\max(\lambda_2,10^{-12})}\right)\right]
 (n_r^\top e_r)^2
 \min\!\left(1,\frac{\lambda_2}{0.05\max(\lambda_3,10^{-12})}\right)
 \min\!\left(1,\frac{A_r^{\rm proj}}{H^2}\right).
\label{eq:ring-priority}
\end{equation}
Eq.~\eqref{eq:ring-priority} ranks only candidates that have passed the eligibility tests.
The dynamic lexicographic priority is $(q_r\nu_r,q_rb_r,-\rho_r)$: $\nu_r$ counts newly covered real cells, $b_r$ counts current boundary edges with two real endpoints, and $\rho_r$ is stable candidate order. All candidates are processed, including zero new-coverage candidates. Affected priorities are updated after each acceptance. A candidate is accepted only when every edge retains at most two incident faces and the shared-edge traversal directions admit consistent face orientations. A conflicting candidate is rejected.

\subsection{Connection identities and boundary correspondences}
After selection, face corners are connected through accepted shared edges at each carrier. Each connected fan receives a distinct node identity. Edge incidence bounds the degree of its link by two; splitting disconnected fans yields a path or cycle at every node. Face orientations supply opposite shared-edge traversals. Every edge receives a unique unordered endpoint identity together with its orientation in each incident face. A reversed traversal induces $t\mapsto1-t$. These assignments define the corner and edge control references of every patch. The layout is frozen only after these identities have been established.

\begin{algorithm}[H]\caption{Observation-supported layout construction}\label{alg:domain}
\begin{algorithmic}[1]
\Require Original fused observations $X$
\State Compute the lattice and observation moments from $X$
\State Enumerate four-cell rings and nonrecursive completions
\State Select faces by support and marginal coverage under incidence and orientation constraints
\State Split disconnected local fans; assign vertex, edge, and orientation identities
\State Freeze the oriented layout and its boundary correspondences as $Q_0$
\end{algorithmic}\end{algorithm}

%% file: tables/benchmark_tnt_details.tex
\begin{tabular}{@{}clrrrrrrrr@{}}\toprule
 & & \multicolumn{8}{c}{TNT7 F-score (\%) $\uparrow$}\\
\cmidrule(lr){3-10}
\shortstack{Process\\repr.} & Method (year) & Barn & Cater. & Church & Court. & Ign. & Meet. & Truck & Mean\\\midrule
\multicolumn{10}{@{}l}{\textbf{Depth-map fusion reference}}\\[2pt]
\scriptsize\shortstack{TSDF\\volume} & TSDF~\cite{tsdf} (1996) & 44.16 & 38.90 & 34.39 & 23.27 & 77.50 & 31.37 & 61.94 & 44.50\\
\midrule
\multicolumn{10}{@{}l}{\textbf{Point-cloud-to-surface benchmark}}\\[2pt]
\scriptsize Points & MVSFormer++~\cite{mvsformerpp} (2024) & 62.10 & 53.53 & 61.57 & 40.90 & 75.02 & 40.55 & 68.79 & 57.50\\
\cmidrule(lr){2-10}
\rowcolor{oursTint}
\multirow{4}{*}{\scriptsize\shortstack[c]{Parametric\\primitives}} & \textbf{VoxelAtlas (ours)} & \rankFirst{59.90} & \rankFirst{51.80} & \rankFirst{56.56} & \rankFirst{35.27} & \rankFirst{82.14} & \rankFirst{36.50} & \rankFirst{69.82} & \rankFirst{56.00}\\
 & ParSeNet~\cite{parsenet} (2020) & 11.92 & 1.97 & 16.39 & 10.72 & 2.89 & 6.63 & 2.72 & 7.61\\
 & BPNet~\cite{bpnet} (2023) & 2.89 & 2.52 & 1.81 & 2.14 & 5.36 & 1.07 & 3.84 & 2.80\\
 & MASH~\cite{mash} (2025) & 41.46 & \rankThird{33.54} & 35.08 & 14.71 & 57.62 & 22.65 & 58.32 & 37.63\\
\cmidrule(lr){2-10}
\multirow{7}{*}{\scriptsize\shortstack[c]{Implicit\\fields}} & SPSR~\cite{spsr} (2013) & 45.21 & 26.46 & 37.63 & 18.57 & \rankThird{69.15} & 30.08 & 49.23 & 39.48\\
 & NKSR~\cite{nksr} (2023) & 48.12 & 23.80 & \rankThird{40.65} & 24.11 & 67.01 & \rankThird{32.25} & 59.39 & 42.19\\
 & NoKSR~\cite{noksr} (2025) & 41.11 & 23.84 & 37.96 & \rankSecond{27.35} & 44.69 & 28.10 & 44.30 & 35.34\\
 & SDF-DRO~\cite{sdfdro} (2025) & 11.97 & 14.73 & 13.00 & 9.51 & 33.71 & 22.59 & 11.59 & 16.73\\
 & RayletDF~\cite{raylet} (2025) & 2.74 & 1.40 & 13.30 & 1.66 & 12.39 & 14.93 & 11.50 & 8.27\\
 & DWG~\cite{dwg} (2025) & 26.06 & 22.47 & 19.47 & 9.54 & 51.72 & 14.70 & 50.44 & 27.77\\
 & FSSR~\cite{fssr} (2014) & 42.88 & 27.63 & 34.86 & 23.36 & 60.95 & 29.03 & 57.06 & 39.40\\
\cmidrule(lr){2-10}
\multirow{2}{*}{\scriptsize\shortstack[c]{Grid crossing\\codes}} & NDC~\cite{ndc} (2022) & 29.81 & 22.61 & 27.68 & 12.93 & 63.36 & 22.33 & 42.70 & 31.63\\
 & UNDC~\cite{ndc} (2022) & \rankSecond{51.96} & 33.24 & \rankSecond{45.00} & 25.92 & 61.81 & \rankSecond{33.98} & \rankSecond{63.03} & \rankSecond{44.99}\\
\cmidrule(lr){2-10}
\multirow{3}{*}{\scriptsize\shortstack[c]{Delaunay\\complex}} & OpenMVS~\cite{openmvs} (software) & \rankThird{50.18} & \rankSecond{34.20} & 38.49 & 22.85 & \rankSecond{71.12} & 31.31 & 53.93 & \rankThird{43.15}\\
 & Scale-space~\cite{scalespace} (2011) & 47.73 & 30.67 & 40.37 & \rankThird{26.02} & 61.45 & 31.83 & \rankThird{60.83} & 42.70\\
 & GreedyDelaunay~\cite{greedydelaunay} (2004) & 42.94 & 25.58 & 35.47 & 17.47 & 58.34 & 28.87 & 52.06 & 37.25\\
\cmidrule(lr){2-10}
\multirow{2}{*}{\scriptsize\shortstack[c]{Triangle\\complex}} & BPA~\cite{bpa} (1999) & 32.81 & 24.62 & 25.63 & 16.90 & 54.60 & 25.20 & 44.55 & 32.04\\
 & GP3~\cite{gp3} (2009) & 35.29 & 28.82 & 24.02 & 14.85 & 65.60 & 23.37 & 56.16 & 35.44\\
\midrule
\multicolumn{10}{@{}l}{\textbf{Image-to-surface benchmark}}\\[2pt]
\cmidrule(lr){2-10}
\multirow{7}{*}{\scriptsize\shortstack[c]{Gaussian\\primitives}} & 3DGS~\cite{gs3d} (2023) & 13.15 & 3.22 & 1.07 & 1.36 & 3.87 & 2.19 & 14.54 & 5.63\\
 & 2DGS~\cite{gs2d} (2024) & 41.56 & 22.23 & 20.55 & 12.00 & 47.85 & 18.87 & 46.67 & 29.96\\
 & PGSR~\cite{pgsr} (2025) & \rankThird{55.51} & 37.64 & 38.45 & 13.64 & \rankFirst{80.90} & 28.42 & \rankSecond{65.34} & 45.70\\
 & RaDe-GS~\cite{radegs} (2026) & 55.38 & 35.22 & 43.58 & 11.15 & 77.39 & \rankThird{36.20} & 62.28 & 45.89\\
 & QGS~\cite{qgs} (2025) & 54.34 & 37.71 & \rankThird{46.55} & 17.42 & 77.47 & 35.38 & 61.11 & 47.14\\
 & GVGS~\cite{gvgs} (2026) & 50.19 & 38.10 & 38.53 & 10.01 & 77.60 & 30.46 & \rankThird{63.21} & 44.01\\
 & AmbiSuR~\cite{ambisur} (2026) & \rankSecond{56.05} & \rankFirst{44.95} & 46.11 & 20.76 & 76.50 & \rankFirst{41.31} & \rankFirst{69.57} & \rankFirst{50.75}\\
\cmidrule(lr){2-10}
\multirow{3}{*}{\scriptsize\shortstack[c]{Gaussian +\\scalar field}} & GOF~\cite{gof} (2024) & 45.76 & 36.63 & 29.84 & \rankFirst{26.01} & 68.03 & 25.12 & 55.20 & 40.94\\
 & MILo~\cite{milo} (2025) & 47.62 & 34.77 & 36.59 & \rankThird{22.52} & 70.33 & 23.99 & 57.68 & 41.93\\
 & CoMe~\cite{come} (2026) & 51.33 & \rankThird{41.16} & \rankSecond{46.67} & \rankSecond{23.04} & \rankThird{77.61} & 32.59 & 58.13 & \rankThird{47.22}\\
\cmidrule(lr){2-10}
\multirow{2}{*}{\scriptsize\shortstack[c]{Sparse\\voxels}} & SVRaster~\cite{svraster} (2025) & 30.09 & 27.27 & 27.68 & 20.60 & 61.74 & 17.22 & 44.19 & 32.68\\
 & GeoSVR~\cite{geosvr} (2025) & \rankFirst{56.75} & \rankSecond{43.66} & \rankFirst{46.92} & 21.43 & \rankSecond{79.59} & \rankSecond{37.23} & 60.52 & \rankSecond{49.44}\\
\cmidrule(lr){2-10}
\multirow{2}{*}{\scriptsize\shortstack[c]{Triangle /\\mesh}} & Triangle Splatting~\cite{trianglesplatting} (2026) & 19.81 & 20.53 & 27.54 & 12.45 & 34.47 & 17.42 & 35.07 & 23.90\\
 & MeshSplatting~\cite{meshsplatting} (2026) & 17.44 & 16.21 & 23.26 & 3.93 & 26.77 & 13.07 & 29.65 & 18.62\\
\cmidrule(lr){2-10}
\multirow{2}{*}{\scriptsize\shortstack[c]{Parametric\\charts}} & MAtCha~\cite{matcha2025} (2025) & 33.71 & 25.49 & 29.23 & 13.17 & 50.02 & 16.82 & 48.36 & 30.97\\
 & Pix2Surf + SfM~\cite{pix2surf} (2020) & 0.01 & 0.00 & \scriptsize Eval.\ fail & \scriptsize Eval.\ fail & 0.00 & \scriptsize Eval.\ fail & 0.12 & \scriptsize 4/7 scored\\
\bottomrule\end{tabular}

%% file: tables/bpnet_whole_scene.tex
\begin{tabular}{lrr}\toprule
Scene & Whole-scene $F$ (\%) & Blockwise $F$ (\%)\\\midrule
Barn & 0.024183 & 2.886198\\
Caterpillar & 0.074524 & 2.522902\\
Church & 0.064517 & 1.811459\\
Courthouse & 0.225030 & 2.143317\\
Ignatius & 0.190082 & 5.360248\\
Meetingroom & 0.030234 & 1.065739\\
Truck & 0.041741 & 3.836982\\\midrule
Seven-scene mean & 0.092902 & 2.803835\\\bottomrule
\end{tabular}

%% file: tables/spsr_postprocessing.tex
\resizebox{\textwidth}{!}{%
\begin{tabular}{@{}lrrrrrrrrr@{}}\toprule
 & \multicolumn{8}{c}{TNT7 F-score (\%) $\uparrow$} & DTU15\\
\cmidrule(lr){2-9}
Method & Barn & Cater. & Church & Court. & Ign. & Meet. & Truck & Mean & CD (mm) $\downarrow$\\\midrule
SPSR + PPS~\cite{pps} & 17.89 & 21.85 & 16.63 & 10.59 & 62.78 & 25.25 & 42.84 & 28.26 & 1.258\\
SPSR + MeshToSS~\cite{meshtoss} & 16.71 & 12.07 & 9.77 & 5.24 & 60.93 & 9.79 & 39.32 & 21.97 & 1.209\\
SPSR + DiffSubFit (CPU)~\cite{diffsubfit} & 5.21 & 6.69 & 9.90 & 1.96 & 24.48 & 3.49 & 5.23 & 8.14 & 1.720\\
\bottomrule
\end{tabular}}\par\smallskip
\resizebox{\textwidth}{!}{%
\begin{tabular}{@{}lrrrrrrrrrrrrrrr@{}}\toprule
 & \multicolumn{15}{c}{DTU15 per-scan CD (mm) $\downarrow$}\\
\cmidrule(lr){2-16}
Method & 24 & 37 & 40 & 55 & 63 & 65 & 69 & 83 & 97 & 105 & 106 & 110 & 114 & 118 & 122\\\midrule
SPSR + PPS & 1.146 & 1.817 & 0.873 & 0.628 & 1.238 & 1.133 & 0.997 & 2.491 & 1.402 & 1.940 & 1.086 & 1.634 & 0.606 & 0.863 & 1.018\\
SPSR + MeshToSS & 0.839 & 1.716 & 0.828 & 0.600 & 1.091 & 1.097 & 0.843 & 2.262 & 2.572 & 1.721 & 1.040 & 1.165 & 0.573 & 0.818 & 0.977\\
SPSR + DiffSubFit (CPU) & 1.604 & 1.804 & 0.905 & 0.649 & 1.018 & 3.704 & 1.099 & 2.284 & 2.767 & 1.974 & 1.141 & 2.599 & 1.967 & 1.163 & 1.117\\
\bottomrule
\end{tabular}}

%% file: tables/spsr_quad_tnt.tex
\begin{tabular}{@{}lrrrrr@{}}\toprule
Scene & \shortstack{Instant\\quad} & \shortstack{Instant\\$\to$ PnS} & \shortstack{QuadriFlow\\quad} & \shortstack{QuadriFlow\\$\to$ PnS} & QuadWild\\\midrule
Barn & 16.3715 & 14.7746 & Fail & Fail & 32.5100\\
Caterpillar & 26.8314 & 26.9313 & Fail & Fail & 7.1687\\
Church & 21.8524 & 20.3997 & Fail & Fail & 34.4961\\
Courthouse & 2.9312 & 2.4446 & Fail & Fail & 10.3847\\
Ignatius & 69.2735 & 69.0074 & 69.3193 & 69.3357 & 27.6964\\
Meetingroom & 28.8133 & 28.3954 & Fail & Fail & Fail\\
Truck & 49.3333 & 49.2792 & 49.1743 & 49.2002 & 31.1901\\
\bottomrule
\end{tabular}

%% file: tables/spsr_quad_dtu.tex
\begin{tabular}{@{}lrrrrr@{}}\toprule
Scene & \shortstack{Instant\\quad} & \shortstack{Instant\\$\to$ PnS} & \shortstack{QuadriFlow\\quad} & \shortstack{QuadriFlow\\$\to$ PnS} & QuadWild\\\midrule
scan24 & 0.8109 & 0.7724 & 0.8089 & 0.7638 & 1.4258\\
scan37 & 1.6622 & 1.7766 & 1.6631 & 1.6484 & 2.3916\\
scan40 & 0.8246 & 0.8246 & 0.8340 & 0.8425 & 1.3745\\
scan55 & 0.5730 & 0.5881 & 0.6106 & 0.5857 & 0.7037\\
scan63 & 1.0771 & 1.1036 & 1.0622 & 1.0521 & 1.2688\\
scan65 & 1.0470 & 1.0565 & 1.0527 & 1.0432 & 1.2799\\
scan69 & 0.8166 & 0.7350 & 0.8070 & 0.7912 & 1.3914\\
scan83 & 2.1018 & 2.2431 & 2.2135 & 2.2004 & 2.1821\\
scan97 & 1.3182 & 1.1771 & 4.8694 & 4.9241 & Fail\\
scan105 & 1.6461 & 1.4664 & 1.6449 & 1.6373 & 1.8931\\
scan106 & 0.9773 & 0.8538 & 0.9903 & 0.9798 & Fail\\
scan110 & 1.1192 & 1.0434 & Fail & Fail & 1.2729\\
scan114 & 0.5011 & 0.5347 & 0.4906 & 0.4981 & 0.6684\\
scan118 & 0.7751 & 0.6855 & 0.7826 & 0.6781 & 1.1810\\
scan122 & 0.9319 & 0.8296 & 0.8934 & 0.8043 & 1.3676\\
\bottomrule
\end{tabular}

%% file: tables/benchmark_dtu.tex
\begin{tabular}{@{}clrrrrrrrrrrrrrrrr@{}}\toprule
 & & \multicolumn{16}{c}{DTU15 mean bidirectional distance (mm) $\downarrow$}\\
\cmidrule(lr){3-18}
\shortstack{Process\\repr.} & Method (year) & 24 & 37 & 40 & 55 & 63 & 65 & 69 & 83 & 97 & 105 & 106 & 110 & 114 & 118 & 122 & Mean \\\midrule
\multicolumn{18}{@{}l}{\textbf{Depth-map fusion reference}}\\[2pt]
\scriptsize\shortstack{TSDF\\volume} & TSDF~\cite{tsdf} (1996) & 0.534 & 1.112 & 0.412 & 0.473 & 0.822 & 1.006 & 0.540 & 0.777 & 0.787 & 0.589 & 0.821 & 0.568 & 0.526 & 0.732 & 0.628 & 0.688 \\
\midrule
\multicolumn{18}{@{}l}{\textbf{Point-cloud-to-surface benchmark}}\\[2pt]
\scriptsize Points & MVSFormer++~\cite{mvsformerpp} (2024) & 0.279 & 0.324 & 0.281 & 0.246 & 0.288 & 0.398 & 0.247 & 0.596 & 0.343 & 0.270 & 0.325 & 0.250 & 0.186 & 0.285 & 0.256 & 0.305 \\
\cmidrule(lr){2-18}
\rowcolor{oursTint}
\multirow{4}{*}{\scriptsize\shortstack[c]{Parametric\\primitives}} & \textbf{VoxelAtlas (ours)} & \rankFirst{0.280} & \rankFirst{0.357} & \rankFirst{0.327} & \rankFirst{0.259} & \rankFirst{0.302} & \rankFirst{0.462} & \rankFirst{0.263} & \rankFirst{0.595} & \rankFirst{0.371} & \rankFirst{0.298} & \rankFirst{0.373} & \rankFirst{0.245} & \rankFirst{0.188} & \rankFirst{0.319} & \rankFirst{0.284} & \rankFirst{0.328} \\
 & ParSeNet~\cite{parsenet} (2020) & 8.237 & 7.754 & 7.958 & 5.300 & 7.959 & 6.762 & 5.661 & 6.722 & 8.628 & 9.288 & 6.255 & 6.184 & 5.479 & 7.955 & 5.139 & 7.019 \\
 & BPNet~\cite{bpnet} (2023) & 2.998 & 3.622 & 3.043 & 2.070 & 2.505 & 3.056 & 2.371 & 2.050 & 2.713 & 2.233 & 2.731 & 1.872 & 2.002 & 2.709 & 2.426 & 2.560 \\
 & MASH~\cite{mash} (2025) & 0.591 & 1.349 & 0.487 & 0.462 & 0.807 & 1.041 & 0.562 & 0.728 & 0.767 & 0.579 & 0.878 & 0.392 & 0.393 & 0.865 & 0.632 & 0.702 \\
\cmidrule(lr){2-18}
\multirow{7}{*}{\scriptsize\shortstack[c]{Implicit\\fields}} & SPSR~\cite{spsr} (2013) & 0.972 & 1.942 & 1.065 & 0.742 & 1.211 & 1.172 & 1.015 & 2.511 & 1.458 & 2.081 & 1.242 & 1.292 & 0.611 & 0.952 & 1.116 & 1.292 \\
 & NKSR~\cite{nksr} (2023) & 0.550 & \rankSecond{1.006} & \rankSecond{0.401} & 0.371 & \rankSecond{0.664} & \rankSecond{0.742} & 0.460 & 0.661 & \rankSecond{0.629} & 0.474 & \rankSecond{0.603} & 0.407 & 0.348 & \rankSecond{0.580} & 0.569 & \rankSecond{0.564} \\
 & NoKSR~\cite{noksr} (2025) & 1.405 & 2.157 & 1.440 & 1.197 & 1.337 & 1.490 & 1.263 & 1.509 & 1.455 & 1.338 & 1.319 & 1.276 & 1.195 & 1.379 & 1.499 & 1.417 \\
 & SDF-DRO~\cite{sdfdro} (2025) & 0.941 & 3.760 & 0.845 & 0.956 & 1.382 & 1.352 & 2.050 & 1.008 & 1.340 & 1.153 & 1.294 & 0.506 & 1.009 & 1.291 & 0.911 & 1.320 \\
 & RayletDF~\cite{raylet} (2025) & 4.260 & 5.870 & 3.950 & 3.280 & 5.110 & 4.620 & 3.740 & 5.430 & 5.120 & 4.560 & 4.830 & 3.160 & 2.970 & 4.890 & 4.210 & 4.400 \\
 & DWG~\cite{dwg} (2025) & 1.891 & 2.392 & 1.472 & 0.702 & 1.746 & 1.749 & 2.067 & 2.152 & 2.664 & 1.746 & 1.794 & 1.625 & 0.461 & 1.665 & 1.673 & 1.720 \\
 & FSSR~\cite{fssr} (2014) & 0.604 & 1.241 & 0.417 & 0.383 & 0.741 & \rankThird{0.819} & 0.455 & 0.644 & \rankThird{0.655} & 0.475 & \rankThird{0.662} & \rankThird{0.328} & \rankThird{0.304} & 0.708 & 0.676 & 0.607 \\
\cmidrule(lr){2-18}
\multirow{2}{*}{\scriptsize\shortstack[c]{Grid crossing\\codes}} & NDC~\cite{ndc} (2022) & 0.591 & 1.350 & 0.606 & 0.431 & 1.025 & 0.986 & 0.718 & 0.848 & 0.892 & 0.579 & 0.843 & 0.499 & 0.416 & 0.709 & 0.674 & 0.745 \\
 & UNDC~\cite{ndc} (2022) & 0.578 & 1.296 & 0.599 & 0.464 & 0.853 & 1.144 & 0.534 & 0.720 & 0.865 & 0.574 & 0.936 & \rankSecond{0.305} & 0.373 & 0.746 & 0.562 & 0.703 \\
\cmidrule(lr){2-18}
\multirow{3}{*}{\scriptsize\shortstack[c]{Delaunay\\complex}} & OpenMVS~\cite{openmvs} (software) & 0.656 & 1.279 & \rankThird{0.411} & 0.415 & 1.011 & 0.925 & 0.711 & 0.829 & 0.898 & 0.664 & 0.668 & 0.469 & 0.352 & 0.830 & 0.726 & 0.723 \\
 & Scale-space~\cite{scalespace} (2011) & \rankThird{0.493} & 1.119 & 0.432 & \rankThird{0.359} & 0.708 & 0.853 & \rankSecond{0.430} & \rankThird{0.628} & 0.667 & \rankSecond{0.456} & 0.677 & 0.335 & 0.323 & \rankThird{0.610} & \rankThird{0.481} & 0.571 \\
 & GreedyDelaunay~\cite{greedydelaunay} (2004) & 0.762 & \rankThird{1.020} & 0.533 & 0.606 & 0.845 & 0.873 & 0.590 & 0.693 & 0.927 & 0.680 & 0.842 & 0.413 & \rankSecond{0.298} & 0.743 & 0.743 & 0.704 \\
\cmidrule(lr){2-18}
\multirow{2}{*}{\scriptsize\shortstack[c]{Triangle\\complex}} & BPA~\cite{bpa} (1999) & 0.504 & 1.106 & 0.419 & 0.375 & \rankThird{0.694} & 0.850 & \rankThird{0.440} & \rankThird{0.628} & 0.665 & \rankThird{0.457} & 0.681 & 0.362 & 0.345 & 0.626 & 0.500 & 0.577 \\
 & GP3~\cite{gp3} (2009) & \rankSecond{0.454} & 1.139 & 0.452 & \rankSecond{0.357} & 0.706 & 0.853 & \rankSecond{0.430} & \rankSecond{0.623} & \rankThird{0.655} & 0.462 & 0.679 & 0.339 & 0.315 & 0.623 & \rankSecond{0.444} & \rankThird{0.569} \\
\midrule
\multicolumn{18}{@{}l}{\textbf{Image-to-surface benchmark}}\\[2pt]
\cmidrule(lr){2-18}
\multirow{7}{*}{\scriptsize\shortstack[c]{Gaussian\\primitives}} & 3DGS~\cite{gs3d} (2023) & 2.164 & 1.625 & 1.818 & 1.637 & 3.246 & 2.220 & 1.633 & 2.083 & 2.047 & 1.915 & 1.709 & 2.168 & 1.203 & 1.474 & 1.275 & 1.881 \\
 & 2DGS~\cite{gs2d} (2024) & 0.547 & 0.946 & 0.383 & 0.590 & 1.056 & 1.315 & 0.930 & 1.364 & 1.459 & 0.677 & 0.680 & 1.293 & 0.640 & 0.758 & 0.582 & 0.881 \\
 & PGSR~\cite{pgsr} (2025) & 0.430 & 0.674 & 0.387 & 0.418 & 0.885 & 0.924 & 0.584 & 1.288 & 0.994 & 0.640 & 0.425 & 0.694 & 0.350 & 0.407 & 0.452 & 0.637 \\
 & RaDe-GS~\cite{radegs} (2026) & 0.382 & 0.584 & 0.309 & 0.383 & 0.947 & 0.667 & 0.531 & 1.365 & 0.940 & 0.617 & 0.453 & 0.659 & 0.360 & 0.356 & 0.411 & 0.598 \\
 & QGS~\cite{qgs} (2025) & 0.397 & 0.575 & \rankThird{0.285} & \rankThird{0.334} & \rankSecond{0.811} & 0.591 & 0.470 & \rankThird{1.125} & 0.942 & \rankThird{0.564} & 0.471 & 0.693 & 0.307 & 0.345 & \rankThird{0.331} & 0.549 \\
 & GVGS~\cite{gvgs} (2026) & \rankFirst{0.312} & \rankSecond{0.458} & \rankSecond{0.270} & \rankFirst{0.288} & \rankFirst{0.798} & \rankSecond{0.514} & \rankThird{0.441} & \rankSecond{1.072} & \rankSecond{0.842} & \rankSecond{0.538} & \rankThird{0.369} & \rankSecond{0.561} & \rankSecond{0.284} & \rankFirst{0.300} & \rankFirst{0.314} & \rankSecond{0.491} \\
 & AmbiSuR~\cite{ambisur} (2026) & \rankSecond{0.314} & \rankFirst{0.409} & \rankFirst{0.256} & \rankSecond{0.306} & 1.092 & \rankFirst{0.467} & \rankFirst{0.407} & \rankFirst{0.976} & \rankFirst{0.597} & \rankFirst{0.509} & \rankSecond{0.343} & \rankFirst{0.473} & \rankFirst{0.268} & \rankSecond{0.328} & \rankSecond{0.319} & \rankFirst{0.471} \\
\cmidrule(lr){2-18}
\multirow{3}{*}{\scriptsize\shortstack[c]{Gaussian +\\scalar field}} & GOF~\cite{gof} (2024) & 0.855 & 1.097 & 0.720 & 0.657 & 1.559 & 1.360 & 1.139 & 1.882 & 1.579 & 1.208 & 0.857 & 1.489 & 0.830 & 0.859 & 0.819 & 1.127 \\
 & MILo~\cite{milo} (2025) & 0.462 & 0.755 & 0.333 & 0.377 & \rankThird{0.823} & 0.805 & 0.699 & 1.222 & 1.241 & 0.666 & 0.630 & 0.966 & 0.373 & 0.801 & 0.493 & 0.710 \\
 & CoMe~\cite{come} (2026) & 0.812 & 1.206 & 0.616 & 0.790 & 1.300 & 1.827 & 1.232 & 1.201 & 1.575 & 1.268 & 1.334 & 1.525 & 1.120 & 2.072 & 0.954 & 1.255 \\
\cmidrule(lr){2-18}
\multirow{2}{*}{\scriptsize\shortstack[c]{Sparse\\voxels}} & SVRaster~\cite{svraster} (2025) & 0.716 & 0.807 & 0.457 & 0.363 & 0.910 & 0.746 & 0.883 & 1.226 & 1.276 & 0.621 & 0.636 & 1.079 & 0.438 & 0.571 & 0.460 & 0.746 \\
 & GeoSVR~\cite{geosvr} (2025) & \rankThird{0.330} & \rankThird{0.515} & 0.294 & 0.390 & 0.867 & \rankThird{0.523} & \rankSecond{0.421} & 1.304 & \rankThird{0.864} & 0.634 & \rankFirst{0.339} & \rankThird{0.610} & \rankThird{0.297} & \rankThird{0.338} & 0.380 & \rankThird{0.540} \\
\cmidrule(lr){2-18}
\multirow{2}{*}{\scriptsize\shortstack[c]{Triangle /\\mesh}} & Triangle Splatting~\cite{trianglesplatting} (2026) & 1.520 & 1.602 & 1.494 & 1.260 & 2.267 & 1.459 & 1.473 & 1.721 & 1.998 & 1.087 & 1.301 & 1.759 & 1.498 & 1.364 & 1.482 & 1.552 \\
 & MeshSplatting~\cite{meshsplatting} (2026) & 1.182 & 1.190 & 1.622 & 1.395 & 1.945 & 2.100 & 1.752 & 1.882 & 1.657 & 1.238 & 1.612 & 2.957 & 1.407 & 1.527 & 1.562 & 1.669 \\
\cmidrule(lr){2-18}
\multirow{2}{*}{\scriptsize\shortstack[c]{Parametric\\charts}} & MAtCha~\cite{matcha2025} (2025) & 0.704 & 1.007 & 0.588 & 0.644 & 0.931 & 1.018 & 0.781 & 1.616 & 1.296 & 1.042 & 0.726 & 1.114 & 0.667 & 0.733 & 0.680 & 0.903\\
 & Pix2Surf + SfM~\cite{pix2surf} (2020) & 11.091 & 8.289 & 8.509 & 8.144 & 8.753 & 7.492 & 7.093 & 8.830 & 9.725 & 6.474 & 7.123 & 9.518 & 9.065 & 8.580 & 6.991 & 8.378 \\
\bottomrule\end{tabular}

%% file: tables/mvs_sources.tex
\begin{tabular}{lrrrrrr}\toprule
MVS source & Barn & Caterpillar & Ignatius & Meetingroom & Truck & Mean\\\midrule
ACMMP~\cite{acmmp} & 61.31/58.45 & 58.31/52.67 & 73.03/68.24 & 46.05/42.55 & 27.32/25.94 & 53.20/49.57\\
CasDiffMVS~\cite{casdiffmvs} & 65.95/63.63 & 53.38/50.06 & 70.75/78.08 & 48.25/43.43 & 26.04/22.88 & 52.88/51.62\\
CasMVSNet~\cite{casmvsnet} & 56.85/56.09 & 46.70/41.22 & 66.85/73.13 & 26.32/22.72 & 26.64/23.22 & 44.67/43.28\\
DPE-MVS~\cite{dpemvs} & 56.56/55.75 & 55.98/51.24 & 71.79/70.43 & 40.62/36.67 & 23.84/23.66 & 49.76/47.55\\
Effi-MVS~\cite{effimvs} & 64.78/62.45 & 51.99/48.38 & 72.65/78.26 & 45.56/41.44 & 27.00/21.93 & 52.40/50.49\\
GBiNet~\cite{gbinet} & 58.72/57.41 & 55.23/53.68 & 69.75/78.87 & 20.79/17.43 & 24.01/22.84 & 45.70/46.05\\
GoMVS~\cite{gomvs} & 61.83/58.59 & 61.94/58.08 & 74.31/77.62 & 30.13/26.27 & 24.31/23.11 & 50.50/48.73\\
HPM-MVS~\cite{hpmmvs} & 62.02/58.93 & 59.39/53.92 & 74.03/69.73 & 46.01/42.64 & 27.02/26.05 & 53.69/50.25\\
IterMVS~\cite{itermvs} & 57.34/59.18 & 42.53/36.97 & 60.08/70.73 & 42.36/35.91 & 24.26/22.04 & 45.31/44.96\\
MonoMVSNet~\cite{monomvsnet} & 1.34/0.92 & 60.65/56.30 & 78.82/80.97 & 43.38/38.72 & 28.49/24.43 & 42.53/40.27\\
MVSFormer++~\cite{mvsformerpp} & 62.10/59.90 & 53.53/51.80 & 75.02/82.14 & 40.55/36.50 & 68.79/69.82 & 60.00/60.03\\
MVSMamba~\cite{mvsmamba} & 0.02/0.02 & 65.80/60.47 & 82.96/80.05 & 11.31/8.39 & 20.30/20.78 & 36.08/33.94\\
MVSTER~\cite{mvster} & 57.38/54.20 & 51.66/46.31 & 66.80/71.89 & 37.89/31.35 & 26.11/23.62 & 47.97/45.48\\
PatchmatchNet~\cite{patchmatchnet} & 55.65/52.00 & 49.63/44.83 & 63.97/69.09 & 18.97/15.49 & 22.91/22.87 & 42.23/40.86\\
TransMVSNet~\cite{transmvsnet} & 61.62/60.38 & 54.28/52.13 & 68.43/77.97 & 33.05/28.99 & 25.01/23.84 & 48.48/48.66\\
UniMVSNet~\cite{unimvsnet} & 58.96/55.01 & 60.75/55.06 & 74.64/77.67 & 22.21/19.09 & 26.62/24.84 & 48.63/46.34\\
\bottomrule\end{tabular}

%% file: sections/observation_errors.tex
\subsection{Real-observation error measurements}\label{app:realerrors}
The measurements characterize local normal offsets and sheet thickness in fused MVS observations. Sixteen sources on Barn, Caterpillar, Ignatius, Meetingroom, and Truck comprise 80 TNT method--scene cases. We first exclude the gross acquisition failures MonoMVSNet~\cite{monomvsnet}--Barn and MVSMamba~\cite{mvsmamba}--Barn, whose input F-scores are 1.34\% and 0.02\%, respectively; they retain only 19 and zero locally certified reference anchors. Source-specific local support, geometric-consistency, and valid-pair criteria leave 76 cases measurable for fixed-distance offset correlation. The reconstruction comparison in Table~\ref{tab:mvssources} retains all eighty source--scene combinations, including the two failures. DTU uses the available observations from its 15 scans. GT reference scans supply anchors and consistently oriented normals in the evaluation frame. Within a scene, sources use the same anchor locations, followed by source-specific support certification. All measurements in this subsection are reference-based experimental diagnostics.

\paragraph{Local support and offset.}
At reference anchor $a$ with unit normal $n_a$, collect observations in the normal cylinder of radius 20\,mm and half-length 100\,mm. Their signed axial coordinates are $d_i=n_a^\top(p_i-a)$. Read the original cylinder median,
\begin{equation}
 \widehat Z_{\rm obs}(a)=\operatorname{med}_{0.25\,\mathrm{mm}}\{d_i:p_i\in\mathcal C_a\}.
\end{equation}
The cylinder must contain at least 16 observations, with at least eight in each deterministic exact-XYZ group. Distinct XYZ coordinates are assigned to two groups by a fixed coordinate hash, keeping identical positions in the same group. The median uses the middle order statistics of a 0.25\,mm histogram, averaging the two middle bin centers for even counts. For basin detection, smooth a 1\,mm axial histogram with $[1,2,1]/4$. Keep peaks with height and prominence at least 25\% of the maximum and separation of at least two bins. Valleys bound the basins, and a single peak takes the full axial interval. The basin of the highest peak must contain at least 20 observations. Its raw covariance, with ordered eigenvalues $\lambda_1\leq\lambda_2\leq\lambda_3$, must satisfy $\lambda_2/\max(\lambda_3,10^{-30})>0.05$ and $\lambda_1/\max(\lambda_2,10^{-30})\leq0.35$, with $|n_{\rm local}^\top n_a|\geq0.9$. Retain the original cylinder median if it falls within this half-open basin. Coverage is the retained reference-anchor fraction, with a TNT median of 26.85\% and method-wise scene medians of 20.53\%--35.74\%.

\paragraph{Spatial correlation and residual rigid mode.}
Correlation uses anchor pairs at $[40,60)$\,mm separation with reference-normal dot product at least 0.95. Along the unit anchor-to-anchor direction $e$, a cylinder with normal $n$ projects to a half-width of $100|e^\top n|+20\sqrt{1-(e^\top n)^2}$ in mm. Anchor separation must exceed the sum of both half-widths, both anchor displacements from float32 rounding, and $0.001$\,mm. Each case requires at least 30 distinct valid pairs and nonzero variance at both ends. An anchor may participate in several pairs. The rigid diagnostic fits the normal projection of an infinitesimal rigid displacement by full-rank least squares on the retained anchors,
\begin{equation}
 z_{\rm rigid}(a)=n_a^\top\bigl(t+\omega\times(a-a_0)\bigr),
\end{equation}
with a fixed scene origin $a_0$. The raw offset is used for amplitude summaries; the residual after subtracting this fitted mode is used for the post-rigid correlation and retained-RMS summaries.

\begin{table}[H]\centering\footnotesize
\begin{tabular}{p{.50\textwidth}p{.40\textwidth}}\toprule
TNT measurement & Result\\\midrule
Available method--scene cases / fixed-window measurable cases & 80 / 76\\
Positive fixed-window correlations & 76 / 76 measurable cases\\
Median offset correlation, raw / post-rigid & 0.937669 / 0.937434\\
Rigid explained fraction, median / p90 / maximum & 2.5143\% / 12.2488\% / 39.0415\%\\
Cases with rigid explained fraction below 10\% & 68 / 78 valid rigid-fit cases\\
Post-rigid retained RMS, median & 98.7348\%\\
Method-wise scene medians of $p_{50}(|\widehat Z_{\rm obs}|/\tau)$ & 0.4917--0.6250\\
Method-wise scene medians of $p_{90}(|\widehat Z_{\rm obs}|/\tau)$ & 1.7188--2.3750\\
Method-wise scene medians of $P(|\widehat Z_{\rm obs}|>\tau)$ & 21.93--32.13\%\\
Valid cases with finite amplitude statistics and $p_{90}>\tau$ & 78 / 78\\\bottomrule
\end{tabular}
\caption{\textbf{Measured offset structure on TNT.} Amplitude ranges summarize method-wise medians over valid scenes. Correlation and rigid summaries use their respective validity criteria. The scene's official evaluation tolerance is $\tau$.}\label{tab:realoffsets}\end{table}

At the same fixed physical window, DTU has 61 measurable cases among 240 method--scan cases. Of these, 57 correlations are positive and four are nonpositive; the median is 0.416831. This scan-dependent support is reported separately from the TNT summary.

\paragraph{Within-sheet thickness and split-position variation.}
Within the frozen dominant basin, merge exact duplicate coordinates and fit a plane with equal weight per distinct position. With centroid $\mu_a$ and fitted normal $\widehat n_a$, define
\begin{equation}
 r_i=\widehat n_a^\top(p_i-\mu_a),\qquad
 \widehat\sigma_w(a)=1.4826\operatorname{median}_i
 \left|r_i-\operatorname{median}_j r_j\right|.
\end{equation}
The thickness statistic requires at least 20 distinct positions. Split the support by the same deterministic exact-XYZ groups, keeping identical positions in the same half. Each half must contain at least eight distinct positions. Intersect each fitted plane with the anchor's reference-normal axis to obtain $z_f=\widehat n_f^\top(\mu_f-a)/(\widehat n_f^\top n_a)$. Discard splits with a rank-deficient plane fit, nonfinite eigenvalues, or an absolute denominator at most $10^{-8}$. The signed split difference is $\Delta_{\rm split}=z_A-z_B$.

On identical valid supports and 40--60\,mm pairs in 75 TNT cases, the median correlations are 0.936 for $\widehat Z_{\rm obs}$, $-0.010$ for $\Delta_{\rm split}$, and 0.614 for $\widehat\sigma_w$. Across anchors within each case, the correlation between $\widehat\sigma_w$ and $|\widehat Z_{\rm obs}|$ has median Pearson 0.070 and median Spearman 0.126. Thickness varies spatially while carrying information distinct from sheet offset.

For absolute millimeter-valued thickness, the descriptive decomposition of $\log\operatorname{median}\widehat\sigma_w$ assigns scene, method, and interaction shares of 57.5\%, 31.7\%, and 10.8\% on the 14-method, five-scene complete subset. On the 16-method, four-scene complete subset the shares are 50.1\%, 38.6\%, and 11.2\%. Across methods, scene-median thicknesses are 2.76, 2.89, 2.17, 1.86, and 2.41\,mm for Barn, Caterpillar, Ignatius, Meetingroom, and Truck; method-wise five-scene medians range approximately from 1.70 to 3.20\,mm.

%% file: tables/connectivity_details.tex
\begin{tabular}{llrrrr}\toprule
Scene & Proposal evidence & C & K & J & Ours geometry\\\midrule
Barn & TSDF-sign & 46.31 & 46.19 & 44.20 & 47.17\\
 & SPSR-sign & 48.08 & 48.08 & 46.52 & 50.94\\
 & NKSR-sign & 45.74 & 45.98 & 44.25 & 49.81\\
 & UNDC-edge & 46.99 & 47.53 & 45.80 & 53.03\\
 & Ball-union & 39.90 & 40.31 & 42.04 & 45.30\\
 & Voxel-occupancy boundary & 33.03 & 33.77 & 36.79 & 41.14\\
 & Ours layout & 57.98 & 58.65 & 58.11 & 59.90\\
\midrule
Caterpillar & TSDF-sign & 34.72 & 34.35 & 32.26 & 34.81\\
 & SPSR-sign & 35.38 & 36.60 & 34.92 & 39.42\\
 & NKSR-sign & 32.87 & 33.80 & 31.80 & 35.99\\
 & UNDC-edge & 35.36 & 36.71 & 34.71 & 39.40\\
 & Ball-union & 43.20 & 44.38 & 45.52 & 29.57\\
 & Voxel-occupancy boundary & 36.37 & 38.15 & 40.63 & 25.70\\
 & Ours layout & 45.55 & 49.77 & 50.83 & 51.80\\
\midrule
Ignatius & TSDF-sign & 76.36 & 73.91 & 73.79 & 75.46\\
 & SPSR-sign & 70.44 & 70.77 & 70.44 & 73.87\\
 & NKSR-sign & 67.38 & 68.12 & 67.56 & 71.34\\
 & UNDC-edge & 70.62 & 70.44 & 70.20 & 73.01\\
 & Ball-union & 32.38 & 49.57 & 50.96 & 55.35\\
 & Voxel-occupancy boundary & 21.48 & 38.66 & 40.18 & 44.51\\
 & Ours layout & 75.96 & 81.24 & 80.05 & 82.14\\
\midrule
Meetingroom & TSDF-sign & 31.51 & 31.33 & 30.22 & 31.48\\
 & SPSR-sign & 32.54 & 32.38 & 31.40 & 32.66\\
 & NKSR-sign & 31.69 & 31.70 & 30.54 & 32.53\\
 & UNDC-edge & 32.61 & 32.52 & 31.56 & 33.47\\
 & Ball-union & 25.67 & 26.54 & 26.21 & 30.66\\
 & Voxel-occupancy boundary & 22.10 & 23.06 & 23.22 & 27.85\\
 & Ours layout & 37.74 & 37.55 & 36.33 & 36.50\\
\midrule
Truck & TSDF-sign & 65.92 & 64.93 & 64.11 & 67.05\\
 & SPSR-sign & 68.31 & 67.24 & 66.77 & 68.46\\
 & NKSR-sign & 63.02 & 63.53 & 62.47 & 67.52\\
 & UNDC-edge & 64.54 & 64.03 & 63.21 & 69.02\\
 & Ball-union & 37.41 & 52.09 & 51.95 & 62.98\\
 & Voxel-occupancy boundary & 30.21 & 45.38 & 45.54 & 57.50\\
 & Ours layout & 64.36 & 69.06 & 68.64 & 69.82\\
\bottomrule\end{tabular}

%% file: tables/structural.tex
\begin{tabular}{llrrrrrr}\toprule
Scene & Variant & $F$ & $V$ & $E$ & $O$ & $I$ & $U_\ell$\\\midrule
Barn & Full & 59.90 & 0 & 0 & 0 & 0 & 0\\
Barn & Cell centroids & 56.58 & 0 & 0 & 0 & 0 & 0\\
Barn & w/o combinatorial constraints & 61.43 & 843,070 & 181,390 & 593 & 0 & 0\\
Barn & w/o pair exclusion & 62.46 & 0 & 0 & 0 & 1 & 0\\
Barn & w/o local filter & 61.60 & 0 & 0 & 0 & 0 & 323,103\\
Barn & Before safety ($Q_0$) & 62.46 & 0 & 0 & 0 & 1 & 1,142,495\\
Barn & Core only & 59.45 & 0 & 0 & 0 & 0 & 0\\
\midrule
Caterpillar & Full & 51.80 & 0 & 0 & 0 & 0 & 0\\
Caterpillar & Cell centroids & 43.34 & 0 & 0 & 0 & 0 & 0\\
Caterpillar & w/o combinatorial constraints & 48.67 & 334,189 & 56,089 & 292 & 0 & 0\\
Caterpillar & w/o pair exclusion & 48.87 & 0 & 0 & 0 & 1 & 0\\
Caterpillar & w/o local filter & 48.69 & 0 & 0 & 0 & 0 & 138,342\\
Caterpillar & Before safety ($Q_0$) & 48.69 & 0 & 0 & 0 & 1 & 491,834\\
Caterpillar & Core only & 47.94 & 0 & 0 & 0 & 0 & 0\\
\midrule
Ignatius & Full & 82.14 & 0 & 0 & 0 & 0 & 0\\
Ignatius & Cell centroids & 70.67 & 0 & 0 & 0 & 0 & 0\\
Ignatius & w/o combinatorial constraints & 77.79 & 4,585 & 861 & 2 & 0 & 0\\
Ignatius & w/o pair exclusion & 77.71 & 0 & 0 & 0 & 1 & 0\\
Ignatius & w/o local filter & 76.67 & 0 & 0 & 0 & 0 & 2,891\\
Ignatius & Before safety ($Q_0$) & 77.60 & 0 & 0 & 0 & 1 & 12,308\\
Ignatius & Core only & 74.03 & 0 & 0 & 0 & 0 & 0\\
\midrule
Meetingroom & Full & 36.50 & 0 & 0 & 0 & 0 & 0\\
Meetingroom & Cell centroids & 40.85 & 0 & 0 & 0 & 0 & 0\\
Meetingroom & w/o combinatorial constraints & 41.14 & 456,654 & 83,323 & 476 & 0 & 0\\
Meetingroom & w/o pair exclusion & 41.76 & 0 & 0 & 0 & 1 & 0\\
Meetingroom & w/o local filter & 40.36 & 0 & 0 & 0 & 0 & 163,145\\
Meetingroom & Before safety ($Q_0$) & 41.93 & 0 & 0 & 0 & 1 & 576,798\\
Meetingroom & Core only & 37.33 & 0 & 0 & 0 & 0 & 0\\
\midrule
Truck & Full & 69.82 & 0 & 0 & 0 & 0 & 0\\
Truck & Cell centroids & 69.46 & 0 & 0 & 0 & 0 & 0\\
Truck & w/o combinatorial constraints & 73.22 & 66,055 & 8,904 & 41 & 0 & 0\\
Truck & w/o pair exclusion & 73.50 & 0 & 0 & 0 & 1 & 0\\
Truck & w/o local filter & 72.71 & 0 & 0 & 0 & 0 & 34,204\\
Truck & Before safety ($Q_0$) & 73.54 & 0 & 0 & 0 & 1 & 129,185\\
Truck & Core only & 70.39 & 0 & 0 & 0 & 0 & 0\\
\bottomrule\end{tabular}

%% file: tables/basis_scenes.tex
\begin{tabular}{lrrrrr}\toprule
Surface representation & Barn & Caterpillar & Ignatius & Meetingroom & Truck\\\midrule
B\'ezier & 59.90 & 51.80 & 82.14 & 36.50 & 69.82\\
Quadratic B-spline & 59.30 & 53.27 & 82.46 & 35.34 & 70.26\\
Biquadratic Hermite & 59.30 & 53.26 & 82.47 & 35.34 & 70.27\\
\bottomrule\end{tabular}

%% file: tables/real_geometry_W.tex
\begin{tabular}{lrrcr}\toprule
Scene & Input RMS & Surface RMS & Gain 95\% interval & Loss pp\\\midrule
Ignatius & 1.745 & 0.291 & $[0.112,0.203]$ & 0.000\\
Truck & 1.731 & 0.624 & $[0.313,0.408]$ & 0.000\\
Caterpillar & 1.732 & 0.592 & $[0.303,0.395]$ & 0.000\\
Barn & 1.752 & 0.389 & $[0.182,0.276]$ & 1.408\\
Meetingroom & 1.672 & 0.376 & $[0.194,0.254]$ & 0.714\\
\bottomrule\end{tabular}

%% file: tables/real_geometry_Z.tex
\begin{tabular}{llrrcr}\toprule
Scene & Field & Transport RMS & 95\% upper & Gain 95\% interval & Loss pp\\\midrule
Ignatius & Sine & 0.125 & 0.147 & $[0.953,1.003]$ & 0.000\\
Ignatius & Mat\'ern-type & 0.148 & 0.208 & $[0.988,1.016]$ & 0.000\\
Truck & Sine & 0.503 & 0.580 & $[0.982,1.013]$ & 0.109\\
Truck & Mat\'ern-type & 0.485 & 0.575 & $[0.971,1.010]$ & 0.163\\
Caterpillar & Sine & 0.379 & 0.479 & $[0.973,1.008]$ & 0.218\\
Caterpillar & Mat\'ern-type & 0.495 & 0.721 & $[0.971,0.999]$ & 0.163\\
Barn & Sine & 0.381 & 0.511 & $[0.996,1.063]$ & 1.408\\
Barn & Mat\'ern-type & 0.373 & 0.474 & $[0.931,0.978]$ & 1.408\\
Meetingroom & Sine & 0.238 & 0.320 & $[0.986,1.020]$ & 0.714\\
Meetingroom & Mat\'ern-type & 0.251 & 0.305 & $[0.934,0.992]$ & 0.714\\
\bottomrule\end{tabular}

%% file: tables/scalability.tex
\begin{tabular}{lrrrrr}\toprule
Scene & Observations (M) & Safe patches & Monolithic (s) & Chunked (s) & Change\\\midrule
Barn & 184.01 & 11,139,469 & 1028.08 & 1061.72 & $+3.27\%$\\
Caterpillar & 203.43 & 2,236,367 & 365.20 & 369.90 & $+1.29\%$\\
Church & 236.50 & 2,459,023 & 413.39 & 430.58 & $+4.16\%$\\
Courthouse & 102.76 & 14,501,935 & 1451.48 & 1609.02 & $+10.85\%$\\
Ignatius & 73.74 & 180,672 & 63.59 & 71.84 & $+12.98\%$\\
Meetingroom & 84.98 & 3,921,804 & 385.58 & 372.65 & $-3.35\%$\\
Truck & 171.64 & 1,248,773 & 175.36 & 188.35 & $+7.41\%$\\
\midrule
\multicolumn{3}{r}{Seven-scene mean (s)} & 554.67 & \OursTNTSeconds & $+5.70\%$\\
\multicolumn{3}{r}{Five-scene mean (s)} & 403.56 & 412.89 & $+2.31\%$\\
\bottomrule\end{tabular}

%% file: sections/certification.tex
\section{Continuous Certificates and Certified Restriction}\label{app:safety}
Certification operates on the stored biquadratic control nets. It has three proof obligations: each face is regular and injective on its complete parameter square; each pair meets exactly along its identified entity; and these identifications form an oriented manifold domain. A proposed direction, subdivision, or parameter window is accepted only after its associated inequalities are certified.

\subsection{Whole-patch regularity and injectivity}
For a fixed rank-two projection $P_q:\mathbb R^3\to\mathbb R^2$, define $f_q=P_qS_q$ and its $2\times2$ Jacobian $A_q=P_qJ_{S_q}$. One sufficient certificate is
\begin{equation}
 H_q(u,v)=\tfrac12(A_q+A_q^\top)\succ0
 \quad\text{throughout }[0,1]^2.
\end{equation}
For distinct parameter points $x,y$, integration along their connecting segment gives
\begin{equation}
 (f_q(x)-f_q(y))^\top(x-y)
 =\int_0^1(x-y)^\top H_q(y+t(x-y))(x-y)\,dt>0.
\end{equation}
Thus $f_q$, and consequently $S_q$, is injective. Positive definiteness also makes $A_q$ nonsingular and gives $\operatorname{rank}J_{S_q}=2$ everywhere. The fixed-projection univalence alternative~\cite{galenikaido} verifies the P-matrix conditions $A_{11}>0$, $A_{22}>0$, and $\det A>0$ on the entire parameter rectangle. The projection is fixed across all subregions used in a given certificate.

Derivatives and polynomial products are represented in Bernstein form. Convex-hull coefficient bounds enclose their values over each parameter rectangle; de Casteljau subdivision refines unresolved bounds. Determinants are formed as polynomial products before bounding. Interval arithmetic and subdivision bounds use outward rounding to enclose the polynomial defined by the stored controls. Strictly positive lower bounds certify acceptance; proposals without a completed certificate are rejected.

\subsection{Pair relations and complete coverage}
Convex hulls of the patch control nets bound their entire images. A bounding-volume hierarchy enumerates all potentially contacting pairs; strictly separated hull boxes discharge the remaining pairs. Every enumerated pair of retained patches receives the certificate appropriate to its shared domain entity.

For an unrelated pair, strict separation of control hulls proves disjointness. If necessary, subdivide the parameter-product domain and prove separation on every resulting pair of subregions. A scalar spatial separator can also certify $h(S_i)>0>h(S_j)$, or the reverse, throughout both images. Bernstein bounds on a proposed linear or quadratic separator composed with both patches establish the separating inequalities.

An edge pair must share exactly two corner identities. Rotate or reflect each parameter square so the shared edge is the last row of the first net and first row of the second, with corner identities in ascending order. All three seam controls must agree exactly. With $\bar T$ the mean of the reoriented center Jacobians, use the common projection $P=(\bar T^\top\bar T)^{-1}\bar T^\top$ and certify strong monotonicity on both halves. A vertex pair must share exactly one corner identity and its exact location $o$. For the other controls $a_i,b_j$, require an outward-rounded proof that $\min_i n^\top(a_i-o)>0>\max_j n^\top(b_j-o)$, or the reversed signs. First try the difference of the normalized mean offsets of the two nets. The fallback proposes a direction by 16 Gilbert iterations on the normalized offsets $a_i-o$ and $-(b_j-o)$.

Completeness requires traversing the full potential-contact set for the certified core, every proposed window against the protected core, and every potentially contacting pair of retained windows. Proof reuse applies only to unchanged controls and unchanged entity relations from an already certified state.

\subsection{Restriction, coexistence, and final domain}
For a positive-width window $[a,b]\times[c,d]$, exact polynomial restriction has control net
\begin{equation}
 \widehat C=M(a,b)\,C\,M(c,d)^\top,\qquad
 M(a,b)=\begin{pmatrix}
 (1-a)^2&2a(1-a)&a^2\\
 (1-a)(1-b)&a+b-2ab&ab\\
 (1-b)^2&2b(1-b)&b^2
 \end{pmatrix}.
\end{equation}
Each coordinate uses the same transformation. Materialize the stored restricted control net before testing it, so the continuous certificates apply to the delivered coefficients. Window search proposes geometry; whole-domain tests decide admissibility. At most one certified rectangular window is retained from each original face. The source face's original physical observation carriers remain attached to its proposal and determine support priority.

Whole core faces retain their source face, edge, and vertex identities, up to compact reindexing. Each recovered window lies in the interior of its source parameter square and receives a separate face, four edges, and four corner identities. Source observation carriers determine support priority. Shared-edge and shared-vertex certificates apply to core faces with the corresponding identities. A window must be strictly separated from all other retained faces. The final audit builds edge incidences and vertex links from the retained identities and verifies path or cycle links and compatible orientations.

The accepted face maps satisfy, with $D_q=[0,1]^2$,
\begin{equation}\begin{aligned}
 &S_{{\rm safe},q}\ \text{is injective},\\
 &\operatorname{rank}J_{S_{{\rm safe},q}}(u,v)=2\quad\forall(u,v)\in D_q,\\
 &S_{{\rm safe},i}(D_i)\cap S_{{\rm safe},j}(D_j)=\Gamma_{ij},\qquad i\ne j,
\end{aligned}\label{eq:safecontract}\end{equation}
where $\Gamma_{ij}$ is the prescribed shared curve or point, and is empty for unrelated faces.

For the finite accepted network, whole-patch injectivity handles two parameter points on one face, and the pair relations handle points on different faces. Equal spatial positions occur exactly at identified domain entities. Hence the induced map on $|Q_{\rm safe}|$ is injective. Its continuity, compact domain, and Hausdorff target make it an embedding; full-rank patch Jacobians give piecewise regularity, including each patch boundary. Exact $C^0$ agreement follows from the retained shared boundary controls. These are output conditions of the certified construction.

\subsection{Certification execution}\label{app:certaccounting}
First test the complete parameter square of each original face using the left inverse of its center Jacobian as the projection for the positive-definiteness certificate, with up to three levels of bisection in both parameter directions. The control-hull hierarchy splits at the median along the longest center span, breaking ties by face ID. For unrelated pairs, the mean control difference and the two center tangent cross products propose separation directions before up to six subdivision levels in the parameter-product domain. Window regularity uses the positive-definiteness test followed by the P-matrix test when necessary, each with a depth limit of three. Process the potential-contact stream in hierarchy order. An unresolved pair of live faces removes the face with lower observation support, breaking ties in favor of the smaller face ID. On the remaining live faces, examine each vertex fan through its incident shared edges. When several fans remain at a vertex, keep the fan with the largest summed support, breaking ties by larger face count and then smaller minimum face ID. Delete the other fans and revisit the affected vertices until the queue is empty. The protected core uses the surviving faces with their existing identities and orientations.

Start from an inset rectangle of each remaining source face. For each direction $i\in\{u,v\}$, let $L_i$ be the maximum $\ell_1$ norm of the derivative control vectors. The inset on each side is the largest power of two at most $\min(1/16,h/(1024L_i))$, taking $1/16$ for a zero derivative bound. Bisect both directions down to resolution $n=2^{\max(0,\lceil\log_2(H/h)\rceil)}$, with recovery step $h=2$\,mm for TNT and $h=0.125$\,mm for DTU. The priority is the integrated fraction of physical-corner observation mass in the window, with ties settled by breadth-first node rank. A window must pass its local certificate and complete contact checks against the core. An unresolved internal node opens its four children. A certified node terminates that branch, and a subtree whose upper bound is below the current winner is pruned. At most one window survives per original face. Rank these windows by original observation support and then source face ID, traverse their potential contacts, and remove the lower-ranked window when separation cannot be proved. A whole face retains its square, a restricted face contributes one certified window, and any other face is deleted. The final union passes complete pair-relation, incidence, vertex-link, and orientation checks.

\paragraph{Observation-support priorities.}
For source face $q$ with four carrier identities $c_{qk}$, define
\begin{equation}
 s_q=\sum_{k=1}^{4}\log(1+N_{c_{qk}}),
\end{equation}
where $N_c$ counts the original observations and is zero for a virtual carrier. Unresolved core conflicts remove the face with smaller $s_q$; fan support is the sum of $s_q$ over its faces. The tie-break rules above remain unchanged.

Let $d_c$ count occurrences of physical carrier $c$ among source-face corners. Allocate its mass across occurrences and interpolate it on face $q$ as
\begin{equation}\begin{aligned}
 m_{q,ij}&=N_{c_{q,ij}}/d_{c_{q,ij}},\qquad i,j\in\{0,1\},\\
 m_q(u,v)&=\sum_{i,j\in\{0,1\}}B_i^1(u)B_j^1(v)m_{q,ij},
\end{aligned}\end{equation}
with zero mass at virtual corners. A window $W$ on this source face has priority
\begin{equation}
 r_q(W)=\frac{\displaystyle\int_W m_q(u,v)\,du\,dv}
 {\displaystyle\int_{[0,1]^2}m_q(u,v)\,du\,dv}.
\end{equation}
Window recovery rejects inputs containing a source face with zero total mass. Within one source face, prefer the certified window with larger $r_q(W)$, breaking ties by breadth-first node rank. Windows from different source faces are ranked by their source $s_q$ and then source face ID. These weights determine retention order without changing any continuous certificate predicate or proof criterion.